\documentclass[letterpaper]{article} 
\usepackage[preprint]{aaai2027}
\usepackage[hyphens]{url}  
\usepackage{graphicx} 
\usepackage{natbib}  
\usepackage{caption} 
\usepackage{booktabs}

\usepackage{pifont}
\usepackage{amsmath}
\usepackage{amsfonts}
\usepackage{amssymb}
\usepackage{microtype}
\usepackage{xspace}
\usepackage{multirow}
\usepackage{array}
\usepackage{algorithm}
\usepackage{algorithmic}
\newcolumntype{L}[1]{>{\raggedright\arraybackslash}m{#1}}
\newcolumntype{C}[1]{>{\centering\arraybackslash}m{#1}}
\newcommand{\mbcc}{\textnormal{MBCC}}
\newcommand{\branchacc}{\textnormal{BranchAcc}}
\newcommand{\pass}{\textnormal{Pass@10}}
\usepackage{tcolorbox}
\tcbuselibrary{breakable,skins}
\tcbset{breakable}

\newcommand{\methodn}{MBCC\xspace}

\newtcolorbox{obsbox}[1][]{
    colback=gray!5,
    colframe=black!50,
    boxrule=0.6pt,
    boxsep=0pt,
    left=8pt,
    right=8pt,
    top=5pt,
    bottom=5pt,
    #1
}

\title{Beyond Voting: Learning Internal Correction from Answer Competition}

\author{
    Xu Tang\textsuperscript{\rm 1},
    Kun Wang\textsuperscript{\rm 2},
    Haolang Lu\textsuperscript{\rm 3}\corresponding,
    Wenbing Tao\textsuperscript{\rm 1}
}
\affiliations{
    \textsuperscript{\rm 1}Huazhong University of Science and Technology\\
    \textsuperscript{\rm 2}Nanyang Technological University\\
    \textsuperscript{\rm 3}Beijing University of Posts and Telecommunications\\
    xu\_tang@hust.edu.cn, lhl\_2507@bupt.edu.cn
}

\begin{document}

\maketitle

\begin{abstract}
When a large language model is sampled repeatedly for the same
question, the resulting outputs can expose a reachable target
alongside a recurrent competitor.
Such output variation is commonly used for post-hoc voting, verification, or reranking.
A question that remains insufficiently explored is whether such output variation also reveals reusable internal answer competition that can support correction from within the model, rather than merely providing candidates for selection.
In this work, we propose \textbf{Mean Branch-Contrast Correction (MBCC)}, which contrasts a target with a competitor, computes the target-over-competitor gradient of the likelihood margin at the prompt-final post-block residual state, and aggregates these gradients across training examples into a fixed correction direction.
For each held-out prompt, MBCC performs a frozen prefill-only intervention with one hooked prompt prefill and one
small relative-additive update at each layer of a frozen five-layer
window; the ten seeded continuations reuse the resulting intervened
prompt cache, with no decoding-step intervention.
Experiments across four context-grounded datasets and three models show that MBCC consistently improves Pass@10 and substantially outperforms strictly matched Endpoint Activation Difference (EAD) and Probe-based Residual Steering (PRS) baselines.
Further internal analyses show that target and competitor answers form a readable separation in endpoint residuals, while target-over-competitor gradients at the prompt-final post-block residual state provide a more effective signal for intervention.
These results show that recurrent model-generated competitors, when paired with task-provided targets, provide a reusable within-task signal for internal correction.
\end{abstract}

\section{Introduction}

In context-grounded question answering, the evidence required to answer a question is explicitly provided in the input context.
Nevertheless, large language models may still overlook relevant evidence, become distracted by irrelevant or competing information~\cite{shi2023large,liu2024lost,zhou2023context}, or generate answers that are unsupported by the given context~\cite{niu2024ragtruth,ming2025faitheval}.
This instability becomes particularly clear under repeated sampling: for the same question, a model may produce the correct answer in some generations but incorrect answers in others~\cite{wang2023iclr-selfconsistency}, indicating that the correct answer is accessible yet does not consistently dominate generation.
Importantly, incorrect outcomes are not always diffuse, as the same or semantically similar incorrect answers can recur across multiple samples~\cite{tan2025too}. Such recurrence suggests that a reachable target may coexist with a recurrent competitor, forming a reachable-target--recurrent-competitor structure under the same evidence.
Recent studies further show that the factuality of model-generated responses can be decoded from hidden states and that consistency across the internal states of multiple sampled responses can support hallucination detection~\cite{servedio2025hidden,chen2024inside}.
These findings establish that sampled outcomes can carry readable internal signals, but they do not characterize how reachable-target--recurrent-competitor pairs are organized across endpoint structure and branch-conditioned geometry.
This motivates a more specific question:
\begin{obsbox}
\ding{68}\enspace\textbf{Q1}\enspace When repeated sampling exposes a reachable target and a recurrent competitor for the same question, what endpoint structure and branch-conditioned geometry, if any, are reproducible across their internal states?
\end{obsbox}
Repeated sampling makes recurrent answer outcomes observable, but output-level recurrence alone does not establish that these outcomes correspond to reproducible internal organization. We therefore examine whether reachable targets and recurrent competitors are associated with consistent endpoint residuals and branch-level displacements across repeated generations.
If such answer-conditioned structure exists, a seemingly direct way to use it is to derive an intervention direction from the internal differences associated with target and competitor outcomes. Such directions can be constructed from contrasts between two representation groups~\cite{rimsky2024steering,marks2023geometry}, or derived from supervised linear probes trained to discriminate them~\cite{li2023inference}. Clear separation would establish that answer identity is decodable from the endpoint residuals, although probe performance alone does not show that the model functionally uses this information or that the discriminative direction is causally relevant~\cite{hewitt2019designing,belinkov2022probing}.
However, recognizing an answer outcome and changing the model's answer preference are not necessarily the same problem. A highly discriminative direction may primarily capture semantic content or other signatures that emerge after an answer has been formed, without indicating how the pre-generation state should change to favor the target. Thus, even if Q1 identifies reproducible answer-conditioned geometry, its usefulness for intervention remains an open question. This leads to our second question:
\begin{obsbox}
\ding{68}\enspace\textbf{Q2}\enspace Does stronger representational discrimination between answer outcomes translate into more effective control of answer selection?  
\end{obsbox}

To move beyond representational discrimination, a correction direction should be tied directly to the answer preference that we aim to change.
In our setting, this means increasing the likelihood of the target answer relative to a competing answer under the same input.
During offline direction construction, we retain training questions with partial sampling success ($1\le k_{\mathrm{correct}}\le 9$ out of ten) and an incorrect model-generated answer recurring at least twice as a competitor.
For teacher-forced scoring, the target is the task-provided reference chosen by a fixed alias-resolution rule, whereas the competitor is the recurrent generated answer.
At held-out inference, the direction is fixed and no task-provided reference, model-generated competitor, instance-specific gradient, or candidate pool is used.
Since the intervention acts before answer generation, we compute the target-over-competitor likelihood-margin gradient directly at the prompt-final post-block residual state rather than from post-generation states, then normalize and average across training examples into a reusable correction direction.
This leads to our third question:

\begin{obsbox}
\ding{68}\enspace\textbf{Q3}\enspace Can an objective-derived direction provide effective and reusable pre-generation correction?
\end{obsbox}

Following this reasoning, we organize our study around \textbf{Q1}--\textbf{Q3} to examine how the reachable-target--recurrent-competitor structure can support effective internal correction. 
For \textbf{Q1}, we characterize answer-conditioned structure associated with reachable targets and recurrent competitors, finding that endpoint structure is comparatively robust whereas branch-conditioned geometry is more heterogeneous.
For \textbf{Q2}, we compare matched representation-derived directions and find that high endpoint linear discrimination is insufficient for effective pre-generation control. 
For \textbf{Q3}, we introduce \textbf{Mean Branch-Contrast Correction (MBCC)}, which derives a reusable correction direction from the target-over-competitor likelihood objective. 
Across four context-grounded QA datasets and three instruction-tuned models, MBCC improves Pass@10 in all 12 model--dataset settings and consistently outperforms matched representation-derived directions. 
Together, these results distinguish the comparatively robust endpoint structure from the more heterogeneous branch-conditioned geometry and show that aligning the correction direction with the target-over-competitor likelihood objective is more effective than relying on representational separation alone.

\section{Related Work}
Repeated sampling has been widely used to improve or assess the reliability of large language model reasoning and question answering through self-consistency, candidate ranking, and Pass@$k$ evaluation~\cite{chen2021evaluating,wang2023iclr-selfconsistency,marina2026boosting}. Agreement and semantic variation across sampled generations also provide signals for error detection and uncertainty estimation~\cite{manakul2023selfcheckgpt,kuhn2023iclr-semantic,farquhar2024detecting}. Closer to our setting, prior work uses the internal states of sampled responses for hallucination detection or factuality probing~\cite{chen2024inside,servedio2025hidden,kossen2024semanticentropyprobesrobust}, predicts answer correctness before generation~\cite{cencerrado2025no}, or documents gaps between internally represented and externally expressed knowledge~\cite{orgad2024,gekhman2025inside,park2025bridging}. Together, these studies establish that sampled answers contain information beyond a single generation and that outcome-related signals can be read from internal states. However, they do not establish whether a reachable target and a recurrent competitor for the same question form internal structure that can be transformed into a transferable correction signal.

Representation-engineering studies have established hidden states as an interface for analyzing language model behavior, including both static and trajectory-based structure~\cite{zou2023representation,marks2023geometry,damirchi2026truth}, while activation steering has shown that interventions along selected directions can modulate generation~\cite{subramani2022extracting,turner2023steering}. ActAdd and Contrastive Activation Addition (CAA) construct fixed directions from activation differences between positive and negative conditions~\cite{turner2023steering,rimsky2024steering,cui2025PAS}, whereas ITI, Truth Forest, TruthX, and SpARE derive intervention directions through probing, learned representation spaces, or sparse functional features~\cite{li2023inference,chen2024truth,zhang2024truthx,zhao-etal-2025-steering,o2025single}. These families motivate our matched baselines: Endpoint Activation Difference (EAD), a CAA-style endpoint contrast, and Probe-based Residual Steering (PRS), an ITI-inspired probing direction. Gradient-informed methods provide another route to intervention; for example, GrAInS uses gradients for attribution before deriving a representation-based steering direction~\cite{nguyen2026grains} and BiPO~\cite{cao2024personalized} directly optimizes an activation-space steering vector against contrastive preference likelihoods. MBCC instead follows directly from the recurrent sampling structure and the answer preference to be changed, without iterative optimization of the steering vector. It aggregates prompt-final post-block residual-state gradients of the target-over-competitor likelihood margin into reusable task-level correction directions.

\section{From Answer-Conditioned Structure to Functional Correction}
\label{sec:motivation}

\begin{figure*}[t]
    \centering
    \includegraphics[width=0.95\textwidth]{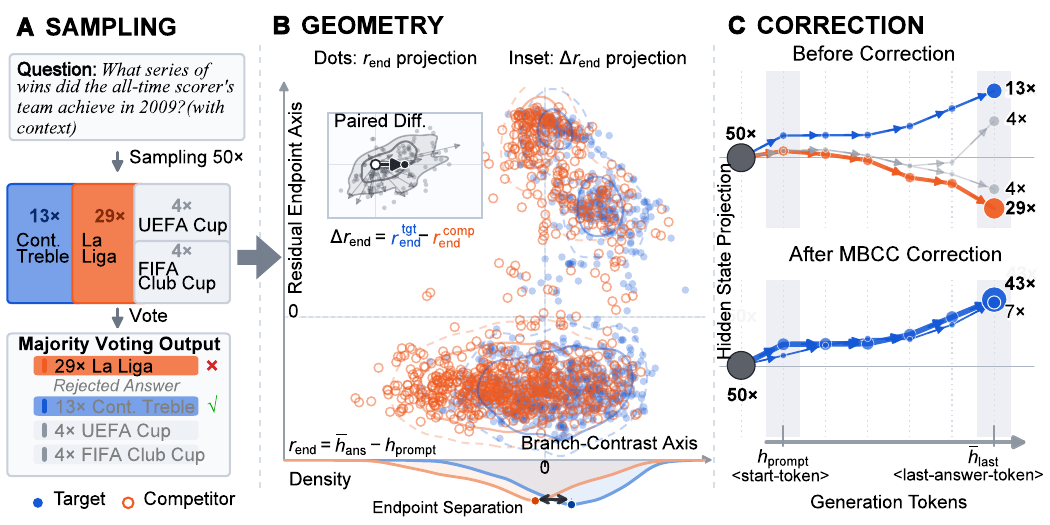}
\caption{\textbf{From sampled answers to internal correction.}
(A) Repeated sampling of a held-out MuSiQue question reveals a reachable target and a dominant recurrent competitor, causing majority voting to fail.
(B) Target and competitor answers exhibit distinct endpoint-residual organization across Qwen3-8B training pairs, with the inset showing their paired differences.
(C) In this selected illustrative case, MBCC reshapes the held-out generation trajectories so that all 50 outputs match the target.
The visualization axes in (B) and (C) are constructed separately and should not be interpreted as the MBCC intervention direction.}
\label{fig:mbcc_overview}
\end{figure*}

\subsection{Branch-Conditioned Geometry}
\label{sec:branch_geometry}

Repeated sampling of the same question often produces a small number of recurring answers rather than unrelated outputs. After answer normalization, we group generations that yield the same answer into an output branch. For an input $x_i$, we denote the task-provided reference selected by a fixed alias-resolution rule by $y_i^{+}$ and the most frequent recurrent model-generated incorrect answer by $y_i^{-}$, referred to as the \emph{target} and \emph{competitor}, respectively. Because they arise from the same question and, when present, the same supporting context, the two branches provide a same-input contrast in answer selection, as illustrated in Fig.~\ref{fig:mbcc_overview}A.

To examine whether this output-level competition has a reproducible internal counterpart, we trace the hidden states associated with the two answer trajectories. Let $h_{i,l}^{\mathrm{prompt}}$ denote the prompt-final post-block residual state at layer $l$, immediately before answer generation. For $s\in\{+,-\}$, let $\mathcal{T}_i^s$ denote the answer-token positions of $y_i^s$, excluding prompt tokens, padding, and terminal EOS, and let $h_{i,t,l}^s$ be the post-block residual state at answer-token position $t\in\mathcal{T}_i^s$ under teacher forcing.
We define the early branch displacement as
\begin{equation}
\Delta h_{i,l}^s
=
h_{i,1,l}^s-h_{i,l}^{\mathrm{prompt}},
\end{equation}
and summarize the answer region by
\begin{equation}
\bar h_{i,l}^{s,\mathrm{ans}}
=
\frac{1}{|\mathcal{T}_i^s|}
\sum_{t\in\mathcal{T}_i^s}
h_{i,t,l}^s,
\;
r_{i,l}^{s,\mathrm{end}}
=
\bar h_{i,l}^{s,\mathrm{ans}}
-
h_{i,l}^{\mathrm{prompt}}.
\end{equation}
The endpoint residual $r_{i,l}^{s,\mathrm{end}}$ captures how each answer trajectory moves away from the prompt-final post-block residual state.
For each question, the paired branch contrast is
\begin{equation}
\Delta r_{i,l}^{\mathrm{end}}
=
r_{i,l}^{+,\mathrm{end}}
-
r_{i,l}^{-,\mathrm{end}}.
\end{equation}
Thus, $\Delta h$ captures the initial branch displacement, whereas
$r_{\mathrm{end}}$ summarizes the full answer region. As shown in Fig.~\ref{fig:mbcc_overview}B, the endpoint representations describe the distributions formed by the target and competitor branches, while $\Delta r_{i,l}^{\mathrm{end}}$ describes their within-question separation. We examine whether these representations exhibit consistent local neighborhoods, centroid separation, and paired directions across questions. We also compare them with states near the beginning of answer generation to determine whether the structure becomes clearer as each branch unfolds. Reproducible separation would show that sampled target--competitor outcomes are systematically reflected in the model's internal states. It would not, however, establish that the same separating direction can effectively control answer selection.

\subsection{From Separation to Functional Correction}
\label{sec:functional_correction}

The branch-conditioned geometry shows how target and competitor outcomes become separated as their generation trajectories unfold. A natural intervention strategy is therefore to derive a representation-derived direction $d_l^{\mathrm{rep}}$ from this separation, for example through a mean contrast or a linear decision boundary between their endpoint representations. Such a direction captures an axis along which the two observed outcomes are distinguishable, as illustrated in Fig.~\ref{fig:mbcc_overview}B.

However, the ability to distinguish two answer outcomes does not directly specify how to change the model before either outcome has been generated. The representation-derived direction is derived from states observed along or after the answer trajectories, whereas the intervention is applied at the shared prompt-final post-block residual state $h_{i,l}^{\mathrm{prompt}}$. It therefore describes how the two branches differ after they unfold, but not necessarily how the prompt-final post-block residual state should move to favor the target branch. Using the same EOS-excluding answer-token set, we define the length-normalized answer-token log-probability score
\begin{equation}
S_{i,l}^{s}(h)
=
\frac{1}{|\mathcal{T}_i^s|}
\sum_{t\in\mathcal{T}_i^s}
\log p_\theta
\!\left(
y_{i,t}^{s}
\mid x_i,y_{i,<t}^{s};
h_{i,l}^{\mathrm{prompt}}=h
\right),
\label{eq:answer_score}
\end{equation}
and the target-over-competitor likelihood margin as
\begin{equation}
M_{i,l}(h)
=
S_{i,l}^{+}(h)-S_{i,l}^{-}(h).
\label{eq:margin}
\end{equation}
Both scores are evaluated under teacher forcing with frozen model parameters. For a small update $\alpha d_l$ applied at the prompt-final post-block residual state, the first-order change in the margin defined in Eq.~\eqref{eq:margin} is
\begin{equation}
\begin{aligned}
&
M_{i,l}\!\left(h_{i,l}^{\mathrm{prompt}}+\alpha d_l\right)
-
M_{i,l}\!\left(h_{i,l}^{\mathrm{prompt}}\right)
\\
&\qquad\approx
\alpha
\left.
\nabla_h M_{i,l}(h)
\right|_{h=h_{i,l}^{\mathrm{prompt}}}^{\!\top}
d_l .
\end{aligned}
\label{eq:local_effect}
\end{equation}
A motivating first-order criterion is
\begin{equation}
\mathbb{E}_i
\left[
\left.
\nabla_h M_{i,l}(h)
\right|_{h=h_{i,l}^{\mathrm{prompt}}}^{\!\top}
d_l
\right]
>0.
\label{eq:functional_condition}
\end{equation}
Because gradient norms vary substantially across questions, MBCC maximizes the scale-balanced alignment surrogate
\[
\mathbb{E}_i[u_{i,l}^{\top}d_l],
\qquad
u_{i,l}=g_{i,l}/\|g_{i,l}\|_2.
\]
Under a unit-norm constraint, the empirical maximizer of this mean alignment is the normalized mean direction in Eq.~(9).
This condition is different from endpoint separation. A direction can strongly discriminate target and competitor representations while remaining weakly aligned with the local change that increases their likelihood margin. As shown conceptually in Fig.~\ref{fig:mbcc_overview}C, functional correction requires a direction defined at the prompt-final post-block residual state and aligned with the target-over-competitor likelihood margin.

\section{Mean Branch-Contrast Correction}
\label{sec:method}

\methodn derives correction directions directly from the target-over-competitor likelihood margin at the prompt-final post-block residual state. It aggregates these local directions across training questions into fixed layer-wise directions, which are applied during the frozen prefill-only intervention and inherited by the ten seeded continuations through the shared intervened prompt cache.

\subsection{From Local Competition to a Shared Direction}
\label{sec:direction_construction}

For each training question, we extract the local change that increases the target-over-competitor likelihood margin at the prompt-final post-block residual state:
\begin{equation}
g_{i,l}
=
\left.
\nabla_h M_{i,l}(h)
\right|_{h=h_{i,l}^{\mathrm{prompt}}}.
\label{eq:mbcc_gradient}
\end{equation}
Both answer likelihoods are evaluated under teacher forcing, while the model parameters remain frozen. Thus, $g_{i,l}$ directly represents how the current prompt-final post-block residual state should change to favor the target over the competitor.

Local gradients may differ substantially in magnitude across questions. To prevent a few high-magnitude examples from dominating, we normalize each gradient and average across the $N$ training questions:
\begin{equation}
u_{i,l}=\frac{g_{i,l}}{\lVert g_{i,l}\rVert_2},
\;
m_l=\frac{1}{N}\sum_{i=1}^{N}u_{i,l},
\;
\widehat m_l=\frac{m_l}{\lVert m_l\rVert_2}.
\label{eq:mbcc_direction}
\end{equation}
The resulting unit vector $\hat{m}_l$ estimates a shared correction component across training questions.
We construct it independently at each layer for each model--dataset pair and freeze it before held-out evaluation, whereas window selection below pools training statistics across the four context-grounded datasets per model.

\paragraph{Frozen prefill-only intervention.}
For each selected layer $l\in W$, MBCC modifies the post-block
residual state at the final prompt token as
\begin{equation}
\widetilde h_{i,l}^{\mathrm{prompt}}
=
h_{i,l}^{\mathrm{prompt}}
+
\eta_l
\lVert h_{i,l}^{\mathrm{prompt}}\rVert_2
\widehat m_l .
\label{eq:mbcc_intervention}
\end{equation}
The fixed main setting uses five selected layers and a total relative budget $\eta_{\mathrm{tot}}=\sum_{l\in W}\eta_l=0.20$, distributed uniformly as $\eta_l=0.04$.
The total budget and its uniform layer-wise allocation were fixed before any correction-outcome evaluation. For each prompt, MBCC performs one hooked prompt prefill firing once at each of the five selected layers; the ten seeded continuations reuse the resulting intervened KV cache with no decoding-time hooks, while all model parameters, directions, windows, operators, and doses remain frozen.

\paragraph{Training-only layer-window selection.}
Layer selection uses only the four context-grounded training pools.
For dataset $d\in\mathcal{D}_{\mathrm{ctx}}$,
representation $x\in\{\Delta h,r_{\mathrm{end}}\}$, and layer $l$,
let
\begin{equation}
u_{i,l}^{x,d}
=
x_{i,l}^{+,d}-x_{i,l}^{-,d},
\;
\mathrm{DSI}_{x,d}(l)
=
\tfrac{
\lVert
N_d^{-1}\!\sum_{i=1}^{N_d}u_{i,l}^{x,d}
\rVert_2
}{
\operatorname{median}_{i}
\lVert u_{i,l}^{x,d}\rVert_2
}.
\label{eq:dsi_dataset}
\end{equation}
For each model, the four dataset-level curves are aggregated using
retained-pair-count weights,
\begin{equation}
A_x(l)
=
\sum_{d\in\mathcal{D}_{\mathrm{ctx}}}
w_d\,\mathrm{DSI}_{x,d}(l),
\qquad
w_d=\frac{N_d}{\sum_{d'}N_{d'}}.
\label{eq:dsi_aggregate}
\end{equation}
The aggregated $\Delta h$ and $r_{\mathrm{end}}$ curves are then max-normalized separately over all candidate decoder layers:
\begin{equation}
\widetilde{\mathrm{DSI}}_x(l)
=
\frac{A_x(l)}
{\max_{l'\in\mathcal{L}}A_x(l')+\epsilon},
\qquad
\epsilon=10^{-12}.
\label{eq:dsi_normalized}
\end{equation}
Here, $\epsilon=10^{-12}$ is used only for numerical stability in max-normalization; the $\Delta h$ and $r_{\mathrm{end}}$ curves are normalized separately.
Let $\mathcal{C}_5$ contain all contiguous five-layer windows over the post-block residual decoder layers. We select
\begin{equation}
W^*
=
\arg\max_{W\in\mathcal{C}_5}
\frac{1}{5}
\sum_{l\in W}
\min\!\left\{
\widetilde{\mathrm{DSI}}_{\Delta h}(l),
\widetilde{\mathrm{DSI}}_{r_{\mathrm{end}}}(l)
\right\}.
\label{eq:window_selection}
\end{equation}
The deterministic tie-breaking rule is specified in Appendix~\ref{app:layer-selection}; no top-score ties occurred for the three evaluated models. This outcome-free rule yields layers $17$--$21$ for Qwen3-8B, $8$--$12$ for Llama-3.1-8B-Instruct, and $26$--$30$ for Gemma-2-9B-it. The selected window is shared by MBCC and all matched controls and is frozen before held-out evaluation.
Since $\hat{m}_l$, $W$, and $\eta_l$ are fixed before evaluation, held-out inference requires neither the task-provided reference nor a model-generated competitor, and involves no online gradient computation or parameter update. 

\begin{figure}[t]
    \centering
    \includegraphics[width=\columnwidth]{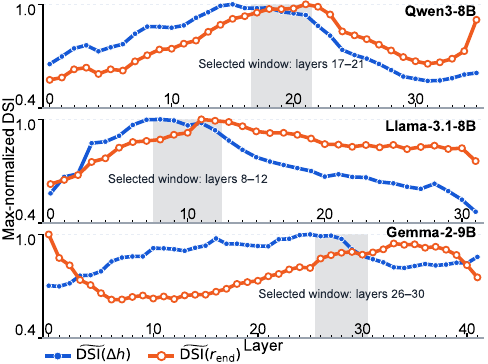}
    \caption{\textbf{Training-only layer-window selection.}
    For each model, dataset-level DSI curves from the four context-grounded training pools are weighted by retained-pair count, aggregated by representation family, and max-normalized across decoder layers. Shading marks the contiguous five-layer window that maximizes the mean dual-high score in Eq.~\eqref{eq:window_selection}. No held-out correction outcome is used.}
\label{fig:figure2}
\end{figure}

\newcommand{\sigbl}{%
  \makebox[0pt][l]{\hspace{0.08em}\textsuperscript{\(\dagger\)}}}
\newcommand{\sigctrl}{%
  \makebox[0pt][l]{\hspace{0.08em}\textsuperscript{*}}}

\section{Experiments and Results}
\subsection{Experimental Setting}
We evaluate MBCC using three instruction-tuned language models of comparable scale: Qwen3-8B~\cite{yang2025qwen3}, Llama-3.1-8B-Instruct~\cite{grattafiori2024llama}, and Gemma-2-9B-it~\cite{team2024gemma}. Our primary evaluation comprises 12 combinations of models and datasets across four context-grounded QA benchmarks, namely MuSiQue~\cite{trivedi-etal-2022-musique}, TriviaQA-RC~\cite{joshi-etal-2017-triviaqa}, SQuAD 1.1~\cite{rajpurkar2016squad}, and HotpotQA~\cite{yang2018hotpotqa}, in which each question is accompanied by supporting context. We further use TriviaQA-QOnly, NQ-Open~\cite{kwiatkowski2019natural}, and FreebaseQA~\cite{jiang2019freebaseqa} as question-only boundary settings, in which no supporting context is provided and answering relies primarily on the model's parametric knowledge. We use the full 2,417-question development set for MuSiQue and fixed 2,000-question evaluation subsets for the remaining datasets. All methods use the model-specific train-only window defined in Eq.~\eqref{eq:window_selection}.
\paragraph{Matched representation-derived controls.}
We compare MBCC with two controls constructed from the same target--competitor training pairs. Define $\operatorname{nrm}(v)=v/\lVert v\rVert_2$. Endpoint Activation Difference (EAD) is the CAA-style control:
\begin{equation}
\widehat m_l^{\mathrm{EAD}}
=
\operatorname{nrm}\!\left(
\frac{1}{N}\sum_{i=1}^{N}
\operatorname{nrm}\!\left(\Delta r_{i,l}^{\mathrm{end}}\right)
\right).
\label{eq:ead_direction}
\end{equation}
Probe-based Residual Steering (PRS), an ITI-inspired control, fits an $\ell_2$-regularized logistic probe to target and competitor endpoint residuals at each layer. Its regularization is selected by deterministic question-grouped five-fold cross-validation using mean fold AUROC; ties within $10^{-12}$ choose the smaller $C$. After selection, the probe is refit on the full training pool and the normalized coefficient vector is used in the target-label orientation, without outcome-dependent sign flipping. EAD, PRS, and MBCC use the same frozen window and the intervention in Eq.~\eqref{eq:mbcc_intervention}; only direction construction differs.

\paragraph{Sampling and evaluation.}
For each question, we draw ten generations with temperature $0.7$, top-$p=0.95$, at most 64 new tokens, and the fixed seed schedule $\{11,22,\ldots,110\}$. Training-pool construction and held-out evaluation use disjoint train and development splits but the same frozen prompt and decoding configurations. They are matched at the configuration level rather than execution-identical: baseline training generations use a vLLM runner, whereas held-out intervention uses a Hugging Face forward-hook runner. Held-out baseline and MBCC runs are paired by question, prompt, pass index, seed, and scorer.
Pass@10 is the primary metric; we additionally report the mean per-generation accuracy (BranchAcc), canonicalized majority-vote accuracy (MV), and accuracy for the fixed seed 11 (Fixed).
Confidence intervals use question-level paired percentile bootstrap; the ten generations of one question are never resampled as independent units.

\subsection{Q1: What Endpoint Structure and Branch-Conditioned Geometry Are Reproducible Across Target--Competitor Pairs?}
\label{sec:q1_geometry}

\begin{figure}[t]
    \centering
    \includegraphics[width=\columnwidth]{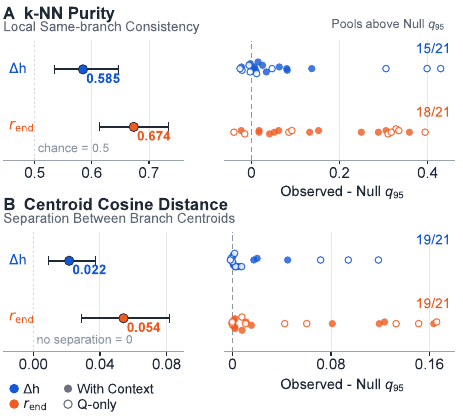}
    \caption{\textbf{Answer-conditioned geometry across 21
    model--dataset training pools.}
    Left: filled circles and black whiskers show unweighted cross-pool means and 95\% percentile bootstrap intervals over 21 pools. Right: per-pool margins above each pool's 95th-percentile permutation null ($q_{95}$, 200 draws; filled: context-grounded, open: question-only), with exceedance counts.}
    \label{fig:figure3}
\end{figure}

Across 21 model--dataset training pools, both branch-level displacements ($\Delta\mathbf{h}$) and endpoint residuals ($\mathbf{r}_{\mathrm{end}}$) exhibit reproducible target--competitor organization, with markedly stronger separation on average in endpoint residuals (Fig.~\ref{fig:figure3}). This organization exceeds pool-specific permutation-null thresholds in most settings, indicating that the target--competitor organization leaves a readable internal signature, clearest in endpoint residuals, although readability alone does not establish controllability.

\begin{table*}[t]
\centering

\begingroup
\small
\setlength{\tabcolsep}{3pt}
\begin{tabular*}{\textwidth}{
@{\extracolsep{\fill}}
ll
rrrr
rr
r@{\,/\,}r@{\,/\,}r
rrr
@{}
}
\toprule
& &
\multicolumn{4}{c}{Pass@10 (\%)} &
\multicolumn{2}{c}{MBCC advantage (pp)} &
\multicolumn{3}{c}{BL$\rightarrow$MBCC} &
\multicolumn{3}{c}{MBCC$-$BL (pp)} \\
\cmidrule(lr){3-6}
\cmidrule(lr){7-8}
\cmidrule(lr){9-11}
\cmidrule(l){12-14}

Dataset
& Model
& BL
& EAD
& PRS
& MBCC
& vs.\ EAD
& vs.\ PRS
& \multicolumn{3}{c}{S/D/N}
& BrAcc
& MV
& Fixed \\
\midrule

\multirow{3}{*}{MuSiQue}
& Qwen
& 26.44 & 27.02 & 26.56 & 33.10\sigbl
& +6.08\sigctrl & +6.54\sigctrl
& 266 & 105 & +161
& +5.20 & +5.25 & +5.34 \\

& Llama
& 39.55 & 39.39 & 39.43 & 43.19\sigbl
& +3.81\sigctrl & +3.76\sigctrl
& 170 & 82 & +88
& +1.17 & +1.94 & +1.03 \\

& Gemma
& 42.66 & 42.45 & 42.57 & 45.59\sigbl
& +3.14\sigctrl & +3.02\sigctrl
& 99 & 28 & +71
& +2.19 & +1.99 & +2.03 \\

\addlinespace[2pt]

\multirow{3}{*}{TriviaQA-RC}
& Qwen
& 73.25 & 73.80 & 73.20 & 75.60\sigbl
& +1.80\sigctrl & +2.40\sigctrl
& 77 & 30 & +47
& +1.52 & +2.00 & +1.85 \\

& Llama
& 81.20 & 81.65 & 81.30 & 83.45\sigbl
& +1.80\sigctrl & +2.15\sigctrl
& 57 & 12 & +45
& +1.04 & +1.25 & +1.00 \\

& Gemma
& 81.80 & 82.00 & 82.15 & 82.25
& +0.25 & +0.10
& 21 & 12 & +9
& $-0.20$ & $-0.10$ & $-0.25$ \\

\addlinespace[2pt]

\multirow{3}{*}{SQuAD 1.1}
& Qwen
& 82.50 & 83.15 & 82.75 & 87.55\sigbl
& +4.40\sigctrl & +4.80\sigctrl
& 130 & 29 & +101
& +4.98 & +5.05 & +5.00 \\

& Llama
& 88.55 & 88.75 & 88.55 & 90.50\sigbl
& +1.75\sigctrl & +1.95\sigctrl
& 64 & 25 & +39
& +2.74 & +2.75 & +2.40 \\

& Gemma
& 89.00 & 89.10 & 89.05 & 89.65\sigbl
& +0.55 & +0.60
& 26 & 13 & +13
& +1.21 & +1.25 & +1.25 \\

\addlinespace[2pt]

\multirow{3}{*}{HotpotQA}
& Qwen
& 55.90 & 55.85 & 55.75 & 58.15\sigbl
& +2.30\sigctrl & +2.40\sigctrl
& 103 & 58 & +45
& +1.65 & +1.50 & +1.50 \\

& Llama
& 62.00 & 62.30 & 62.05 & 66.05\sigbl
& +3.75\sigctrl & +4.00\sigctrl
& 111 & 30 & +81
& +4.11 & +4.15 & +4.10 \\

& Gemma
& 62.35 & 62.30 & 62.30 & 63.70\sigbl
& +1.40\sigctrl & +1.40\sigctrl
& 36 & 9 & +27
& +1.90 & +1.85 & +1.95 \\

\bottomrule
\end{tabular*}

\endgroup

\caption{\textbf{Main correction results and matched representation-derived controls in 12 context-grounded settings.}
BL (baseline), EAD, PRS, and MBCC are absolute Pass@10 (\%); all other metric differences are in percentage points. $S/D/N$ denotes Save/Damage/Net with $N=S-D$. $\dagger$ marks a paired 95\% CI above zero for MBCC--BL, and $^{*}$ marks the corresponding direct MBCC--control comparison. Complete intervals and absolute auxiliary scores are reported in Appendix~\ref{app:main-controls}.}
\label{tab:main_results}
\end{table*}

\subsection{Q2: Does Stronger Representational Discrimination Between Answer Outcomes Translate into More Effective Control of Answer Selection?}

Target--competitor identity is linearly decodable from endpoint residuals: Across the 12 primary settings, the mean grouped out-of-fold AUROC over the five frozen window layers ranges from $0.728$ to $1.000$. This discrimination does not translate into effective held-out control: PRS and EAD change Pass@10 by only $+0.04$ and $+0.21$ pp on macro average, whereas MBCC exceeds them by $+2.76$ and $+2.59$ pp, respectively (Table~\ref{tab:main_results}). For each control, the MBCC advantage is positive in all 12 settings and its paired interval excludes zero in 10/12. Because single answer-surface features can also attain AUROC $\ge 0.80$ in four pools (Appendix~\ref{app:prs-training}), these scores establish endpoint decodability rather than a uniquely semantic representation of correctness.
Under the matched protocol, these results reveal a clear readout--control gap: directions that separate already-formed endpoint outcomes need not effectively correct the shared prompt state before generation. High endpoint discrimination is therefore insufficient for effective pre-generation control.

\subsection{Q3: Can an Objective-Derived Direction Provide Effective and Reusable Pre-Generation Correction?}
Within a model--dataset setting, the target-over-competitor likelihood objective yields a modest shared gradient component that can be reused for held-out correction. On MuSiQue, cross-fitted mean-to-local gradient cosine is $0.140$, $0.135$, and $0.108$ for Qwen, Llama, and Gemma, respectively, with all confidence intervals above zero; the point estimate is positive in all 21 model--dataset training pools. The modest alignment indicates that aggregation captures a shared correction component rather than an instance-optimal direction.
When the resulting training direction is applied to the prompt-final post-block residual state of held-out questions before decoding, MBCC improves Pass@10 in all 12 context-grounded settings (Table~\ref{tab:main_results}), with paired confidence intervals above zero in 11/12. The macro and question-weighted gains are $+2.80$ and $+2.88$ percentage points (pp), respectively, with pooled S/D/N counts of $1{,}160/433/{+}727$. BranchAcc, MV, and Fixed each improve in 11/12 settings (e.g., Qwen--MuSiQue Fixed rises from 22.55\% to 27.89\% and MV from 22.51\% to 27.76\%), indicating that the correction is not limited to introducing a single correct generation. In matched-interface MuSiQue comparisons against gradient-attribution and preference-optimized steering (Appendix~\ref{app:bipo-grains}), non-iterative MBCC outperforms adapted GrAInS on all three models ($+2.61$ to $+5.83$ pp) and exceeds iterative BiPO on Gemma ($+0.95$ pp) while trailing BiPO on Qwen ($-1.70$ pp) and Llama ($-1.78$ pp).

\subsection{Other Findings: Objective Components, Focused Controls, and Gain Anatomy}
Both sides of the contrast contain reusable correction signal, though their relative contributions vary across architectures on MuSiQue (Table~\ref{tab:decomposition_scope}): full MBCC exceeds target-only ($\nabla_h S_{i,l}^{+}$) by $+0.91$, $+1.70$, and $+0.33$ pp for Qwen, Llama, and Gemma, respectively, and differs from competitor-only ($-\nabla_h S_{i,l}^{-}$) by $-0.33$, $+1.28$, and $+1.37$ pp. Because each arm follows the same per-example normalization and nonlinear aggregation as MBCC, the two arms are component ablations rather than an algebraic decomposition whose sum recovers MBCC, and do not imply universal synergy. Competitor-only performs comparably to the full contrast for Qwen, target-only captures most of the gain for Gemma, and Llama shows the clearest benefit from combining both components, while full MBCC provides a single construction without architecture-specific arm selection.

\begin{table}[t]
\centering
\begingroup
\small

\begin{tabular*}{\columnwidth}
{@{\extracolsep{\fill}}lrrrrr@{}}
\toprule
&
\multicolumn{3}{c}{Pass@10 (\%)} &
\multicolumn{2}{c}{MBCC advantage (pp)} \\
\cmidrule(lr){2-4}
\cmidrule(l){5-6}
Model
& Tgt.
& Comp.
& MBCC
& vs.\ Tgt.
& vs.\ Comp. \\
\midrule
Qwen
& 32.19
& 33.43
& 33.10
& $+0.91^{*}$
& $-0.33\phantom{^{*}}$ \\
Llama
& 41.49
& 41.91
& 43.19
& $+1.70^{*}$
& $+1.28\phantom{^{*}}$ \\
Gemma
& 45.27
& 44.23
& 45.59
& $+0.33\phantom{^{*}}$
& $+1.37^{*}$ \\
\bottomrule
\end{tabular*}

\par\smallskip

{
\setlength{\tabcolsep}{3.2pt}
\begin{tabular}{@{}lrrrrr@{\,/\,}r@{\,/\,}r@{}}
\toprule
&
\multicolumn{4}{c}{MBCC--BL (pp)} &
\multicolumn{3}{c@{}}{\multirow{2}{*}{S/D/N}} \\
\cmidrule(lr){2-5}
Regime
& P@10
& BrAcc
& MV
& Fixed
& \multicolumn{3}{c@{}}{} \\
\midrule
Context (12)
& $+2.88$
& $+2.32$
& $+2.44$
& $+2.29$
& $1{,}160$
& $433$
& $+727$ \\
Q-only (8)
& $+0.53$
& $-0.46$
& $+0.01$
& $-0.09$
& $451$
& $366$
& $+85$ \\
\bottomrule
\end{tabular}
}

\endgroup

\caption{\textbf{Objective-component ablations and empirical scope.}
Upper: MuSiQue Pass@10 for target-only ($\nabla S^{+}$),
competitor-only ($-\nabla S^{-}$), and MBCC; the normalized
arms do not algebraically decompose MBCC.
Lower: question-weighted MBCC--BL effects. Q-only excludes
Llama$\times$FreebaseQA because its official exact score is sensitive to trailing punctuation (Appendix~\ref{app:freebase-punctuation}).
$S/D/N$ denotes Save/Damage/Net; $^{*}$ marks a direct
question-paired 95\% CI above zero.}
\label{tab:decomposition_scope}
\end{table}

\begin{figure}[t]
    \centering
    \includegraphics[width=0.95\columnwidth]{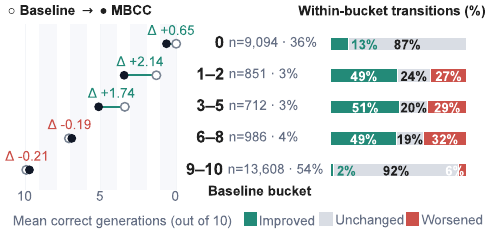}
    \caption{\textbf{MBCC effects by baseline answer coverage.}
    Across 25,251 context-grounded model--question instances, buckets use baseline correct generations out of ten (split-seed check in Appendix~\ref{app:behavior}). Paired open/filled circles compare within-bucket means; bars show improved/unchanged/worsened proportions.}
    \label{fig:figure4}
\end{figure}

\begin{sloppypar}
Focused controls weigh against several simpler explanations. On Qwen$\times$MuSiQue, five norm-matched random directions yield a mean Pass@10 change of $-0.4$ pp, while reversing the MBCC direction produces a $-23.1$ pp change, compared with the $+6.7$ pp gain in the intended direction. In a separate matched MuSiQue audit, the recurrent-common minus matched-alternative Pass@10 differences are $-0.83$,
$+0.58$, and $+0.58$ pp for Qwen, Llama, and Gemma, respectively;
only the Gemma interval excludes zero. These quantities are within-audit direct comparisons rather than differences from the canonical MBCC estimates in Table~\ref{tab:main_results}. The tested alternative therefore does not eliminate the correction effect, without implying competitor-identity invariance. Across 120 fixed model--data\-set--seed comparisons, 111 MBCC effects are positive; early-window Qwen$\times$MuSiQue steering ($+5.5$ pp) and 3/5/7-layer MuSiQue sweeps across all three models (Appendix~\ref{app:direction-specificity}) likewise remain positive with 95\% CIs above zero. Across all held-out questions (Fig.~\ref{fig:figure4}), MBCC rescues 1,160/9,094 zero-coverage instances (12.8\%) and increases 1--2 and 3--5 bucket means by $+2.14$ and $+1.74$, with slight declines in the two highest buckets. Separating grouping from evaluation via a disjoint 5+5 split-seed check (Appendix~\ref{app:behavior}) yields two-way pooled BranchAcc shifts of $+6.65$, $+19.49$, and $+20.69$ pp in $0/5$, $1/5$, and $2/5$ buckets and $-1.62$ pp in $5/5$ (with consistent signs in both split directions), supporting gains in low observed-coverage groups when grouping and evaluation use disjoint seeds.
\end{sloppypar}

\paragraph{Empirical boundary.}
Question-only effects are small and metric-inconsistent
(Table~\ref{tab:decomposition_scope}). Across eight retained cells,
question-weighted MBCC--BL changes are $+0.53$ pp in Pass@10,
$-0.46$ pp in BranchAcc, $+0.01$ pp in MV, and $-0.09$ pp in Fixed
($S/D/N=451/366/{+}85$). Some individual question-only cells show positive Pass@10 changes without recurring consistently across datasets or models (Appendix~\ref{app:question-only}), and on the matched 339-question TriviaQA subset, RC--QOnly BranchAcc differences are positive for all three models while Pass@10 varies. Cross-dataset transfer on Qwen3-8B is similarly selective (Appendix~\ref{app:transfer}): directions transfer positively between MuSiQue and HotpotQA ($+1.75$ and $+5.50$ pp Pass@10), whereas MuSiQue$\to$2WikiMultiHopQA~\cite{ho2020constructing} changes overall Pass@10 by $-2.10$ pp, improving compositional/inference items ($+7.56$/$+6.04$ pp) while reducing comparison/bridge-comparison items ($-6.39$/$-23.59$ pp). These findings mark an empirical boundary without identifying context availability as causal.

\section{Conclusion}
We asked whether repeated sampling reveals not only candidate answers but also a reusable signal for internal correction. Reachable targets and dominant competitors are associated with reproducible answer-conditioned structure in model states, yet directions that read out this structure do not necessarily control subsequent generation. MBCC bridges this readout--control gap by aggregating target-over-competitor likelihood gradients into a shared pre-generation correction direction.
It improves Pass@10 in all 12 context-grounded settings and outperforms matched endpoint-difference and probe-derived controls, whereas its question-only effects are smaller and inconsistent. These findings identify answer competition as a practical source of internal correction signals, while delimiting their scope: the resulting control is reusable within a task and regime, not a universal steering direction.

\section*{Acknowledgments}
This work was supported by the National Natural Science Foundation of
China under Grant No. 62576144  and the Hubei Provincial Science and Technology Plan Project under Grant No. 2025BEB006.

\bibliography{aaai2027}
\clearpage
\appendix
\raggedbottom
\setcounter{secnumdepth}{2}
\makeatletter
\setlength{\@fptop}{0pt}
\setlength{\@dblfptop}{0pt}
\setlength{\@fpsep}{8pt plus 2pt minus 2pt}
\setlength{\@dblfpsep}{8pt plus 2pt minus 2pt}
\setlength{\@fpbot}{0pt plus 1fil}
\setlength{\@dblfpbot}{0pt plus 1fil}
\makeatother
\setcounter{topnumber}{5}
\setcounter{bottomnumber}{3}
\setcounter{totalnumber}{8}
\setcounter{dbltopnumber}{5}
\renewcommand{\topfraction}{0.93}
\renewcommand{\bottomfraction}{0.88}
\renewcommand{\textfraction}{0.05}
\renewcommand{\floatpagefraction}{0.75}
\renewcommand{\dbltopfraction}{0.95}
\renewcommand{\dblfloatpagefraction}{0.72}
\setlength{\floatsep}{6pt plus 2pt minus 1pt}
\setlength{\textfloatsep}{7pt plus 2pt minus 1pt}
\setlength{\dblfloatsep}{6pt plus 2pt minus 1pt}
\setlength{\dbltextfloatsep}{7pt plus 2pt minus 1pt}
\setcounter{table}{0}
\renewcommand{\thetable}{S\arabic{table}}
\setcounter{figure}{0}
\renewcommand{\thefigure}{S\arabic{figure}}
\setcounter{algorithm}{0}
\renewcommand{\thealgorithm}{S\arabic{algorithm}}

\twocolumn[{%
\begin{center}
{\LARGE\bfseries Appendix: Extended Results, Mechanistic Analyses, and Implementation Details\par}
\vspace{1.0em}
\end{center}
}]

\noindent\textbf{Overview of the Appendix.}
This appendix is organized to follow the narrative and research questions of the main paper:
\begin{itemize}
\setlength{\itemsep}{2pt}
\setlength{\parskip}{0pt}
\item \textbf{Appendix~\ref{app:protocol} (Methodological \& Evaluation Details)} specifies model configurations, dataset splits, the shared prompt template, target--competitor pair construction, layer-window tie-breaking, and the prefill-only intervention algorithm.
\item \textbf{Appendix~\ref{app:main-controls} (Extended Main Results \& Readout--Control Gap; Q2 \& Q3)} reports complete confidence intervals and auxiliary scores for Table~\ref{tab:main_results}, full comparisons with EAD, PRS, GrAInS, and BiPO, the local first-order connection to BiPO, and an analysis of answer-surface shortcuts in endpoint probes.
\item \textbf{Appendix~\ref{app:geometry} (Internal Geometry \& Gradient Alignment; Q1)} expands the 21-pool geometric analyses behind Figures~\ref{fig:mbcc_overview} and~\ref{fig:figure3} and examines how endpoint separation relates to local and shared likelihood-margin gradients.
\item \textbf{Appendix~\ref{app:focused-controls} (Ablations, Sensitivity \& Behavioral Anatomy)} details objective-component ablations, alternative competitor choices, direction-specificity controls, dose/window-width/operator sensitivity, disjoint split-seed validation of coverage-stratified gains (Figure~\ref{fig:figure4}), and generation-behavior diagnostics.
\item \textbf{Appendix~\ref{app:boundary} (Scope Boundaries \& Scorer Sensitivity)} provides complete cell-level results for question-only benchmarks, the matched 339-question TriviaQA comparison, the FreebaseQA trailing-punctuation analysis, and cross-dataset direction transfer (including 2WikiMultiHopQA question-type analysis).
\item \textbf{Appendix~\ref{app:cost} (Computational Cost)} profiles wall-time latency, token throughput, and peak GPU memory across offline direction extraction and held-out inference.
\end{itemize}

\section{Methodological and Evaluation Details}
\label{app:protocol}

\subsection{Models, Benchmarks, and Prompting Protocol}
\label{app:models}

Table~\ref{tab:model-runtime-spec} summarizes the three instruction-tuned language models evaluated in our study, and Table~\ref{tab:dataset-split-identity} details the seven question-answering benchmarks and their train/evaluation splits. Four context-grounded benchmarks---MuSiQue, TriviaQA-RC, SQuAD~1.1, and HotpotQA---form our primary evaluation regime, where each question is paired with supporting evidence. Three question-only benchmarks---TriviaQA-QOnly, NQ-Open, and FreebaseQA---omit supporting passages and serve to delineate the parametric-memory boundary of the method. MuSiQue uses its full official train and development splits (19,938 and 2,417 questions); all other datasets use fixed subsets of 20,000 training and 2,000 evaluation questions selected via deterministic SHA-256 hash ordering over example identifiers prior to any model execution. For the cross-dataset transfer analysis in Appendix~\ref{app:transfer}, we additionally evaluate a deterministic SHA-256 2,000-question subset of the 2WikiMultiHopQA~\cite{ho2020constructing} public development split (12,576 questions), scored with official v1.1 exact match/F1 and \texttt{answer\_id} alias/demonym resolution under the same output-cleaning pipeline and linked to official \texttt{type} annotations by sample ID.

\begin{table*}[t]
\centering
\small
\setlength{\tabcolsep}{4pt}
\begin{tabular*}{\textwidth}{@{\extracolsep{\fill}}p{0.18\textwidth}p{0.29\textwidth}p{0.14\textwidth}p{0.20\textwidth}p{0.10\textwidth}@{}}
\toprule
Model & Public checkpoint & Layers \(\times\) hidden dim. & Runtime & Selected window \\
\midrule
Qwen3-8B & Qwen/Qwen3-8B & \(36\times4096\) & bf16; SDPA; left padding & 17--21 \\
Llama-3.1-8B-Instruct & meta-llama/Llama-3.1-8B-Instruct & \(32\times4096\) & bf16; SDPA; left padding & 8--12 \\
Gemma-2-9B-it & google/gemma-2-9b-it & \(42\times3584\) & bf16; SDPA; left padding & 26--30 \\
\bottomrule
\end{tabular*}
\caption{Evaluated model checkpoints, architectures, inference configuration, and train-selected intervention windows.}
\label{tab:model-runtime-spec}
\end{table*}

\begin{table*}[t]
\centering
\small
\renewcommand{\arraystretch}{1.12}
\setlength{\tabcolsep}{2pt}
\begin{tabular*}{\textwidth}{@{\extracolsep{\fill}}L{0.115\textwidth}L{0.075\textwidth}L{0.205\textwidth}C{0.115\textwidth}C{0.105\textwidth}L{0.135\textwidth}L{0.155\textwidth}@{}}
\toprule
\textbf{Dataset} & \textbf{Regime} & \textbf{Source / config} & \textbf{\shortstack{Source rows\\train/dev}} & \textbf{\shortstack{Frozen\\train/dev}} & \textbf{Context policy} & \textbf{Scorer} \\
\midrule
MuSiQue & Context & \shortstack[l]{musique\\ans\_v1.0} & 19,938 / 2,417 & 19,938 / 2,417 & \shortstack[l]{official full\\context} & MuSiQue EM/F1 \\
TriviaQA-RC & Context & \shortstack[l]{mandarjoshi/trivia\_qa\\rc} & 138,384 / 17,944 & 20,000 / 2,000 & entity-first top1 & \shortstack[l]{TriviaQA alias\\EM/F1} \\
SQuAD 1.1 & Context & \shortstack[l]{rajpurkar/squad\\plain\_text} & 87,599 / 10,570 & 20,000 / 2,000 & \shortstack[l]{provided\\paragraph} & SQuAD EM/F1 \\
HotpotQA & Context & \shortstack[l]{hotpotqa/hotpot\_qa\\distractor} & 90,447 / 7,405 & 20,000 / 2,000 & full context & HotpotQA EM/F1 \\
TriviaQA-QOnly & Boundary & \shortstack[l]{trivia\_qa\\unfiltered.nocontext} & 87,622 / 11,313 & 20,000 / 2,000 & empty context & \shortstack[l]{TriviaQA alias\\EM/F1} \\
NQ-Open & Boundary & \shortstack[l]{efficientqa/nq-open\\open} & 87,925 / 3,610 & 20,000 / 2,000 & empty context & \shortstack[l]{NQ alias\\accuracy} \\
FreebaseQA & Boundary & \shortstack[l]{kelvin-jiang/FreebaseQA\\v1.0} & 20,358 / 3,994 & 20,000 / 2,000 & empty context & \shortstack[l]{FreebaseQA exact\\accuracy} \\
\bottomrule
\end{tabular*}
\caption{Benchmark datasets, evaluation splits, context policies, and official scoring metrics. Context-grounded benchmarks form the primary evaluation regime; question-only benchmarks probe parametric-memory boundary behavior.}
\label{tab:dataset-split-identity}
\end{table*}

To ensure clean answer branches and direct comparability across methods, all models and experimental arms share a single short-answer prompt template rendered through each model's native chat template (with Qwen3 run in non-reasoning mode via \texttt{enable\_thinking=false}, and Gemma folding the system instruction into the user turn per its tokenizer template). Question-only benchmarks pass an empty string for \texttt{\{context\}}:

\begingroup
\scriptsize
\begin{verbatim}
System:
You are a careful question
answering assistant.
Return only the final short answer.
Do not explain your reasoning.

User:
Answer the question with the shortest
possible answer.
Use the context only if it is provided.
Do not explain.
Do not write a sentence.
Do not restate the question.
Return only the answer span itself.
Output exactly one line.
Return only the entity, name, date,
number, or short phrase.

Context:
{context}

Question: {question}

Final short answer:
\end{verbatim}
\endgroup

For every question in both training-pool construction and held-out evaluation, we sample ten continuations at temperature \(0.7\), top-\(p=0.95\), and a maximum of 64 new tokens without stop strings, using ten prespecified random seeds (\(\{11, 22, 33, 44, 55, 66, 77, 88, 99, 110\}\) for pass indices \(0,\ldots,9\)). Held-out baseline (BL), \mbcc{}, EAD, PRS, and all ablation arms share the exact same Hugging Face forward-hook evaluation runner, prompt, seed schedule, and official dataset scorers; BL differs solely by disabling the prefill hook.

\subsection{Target--Competitor Pair Construction}
\label{app:pair-construction}

\mbcc{} learns its correction signal from training questions where repeated sampling exposes genuine internal competition---that is, where the correct answer is reachable (\(1 \le k_{\mathrm{correct}} \le 9\) out of ten samples) alongside a recurrent model-generated error. Algorithm~\ref{alg:target-competitor-construction} summarizes the deterministic pair-extraction procedure, and Table~\ref{tab:pair-eligibility-exclusions} reports the resulting sample counts across all 21 model--dataset training pools.

\begin{algorithm}[tb]
\caption{Target--Competitor Construction}
\label{alg:target-competitor-construction}
\begin{algorithmic}[1]
\STATE \textbf{Input:} scored ten-generation training run, task answer aliases, frozen scorer canonicalizer.
\STATE Canonicalize every generation and group generations into answer branches by canonical string.
\STATE Compute \(k_{\mathrm{correct}}\), the number of scorer-equivalent correct generations.
\STATE Retain only \(1\le k_{\mathrm{correct}}\le9\).
\STATE Resolve \(y_i^+\) to the first task-provided answer alias under the frozen alias order.
\STATE Rank generated wrong answer branches by descending frequency, lowest pass index, and canonical string.
\STATE Select \(y_i^-\) from the winning wrong branch's lowest-pass member; require branch frequency at least two.
\STATE Exclude empty target text, empty competitor text, empty teacher-forced answer span, token-boundary mismatch, non-finite or near-zero gradients, and cases without a stable competitor.
\STATE \textbf{Output:} the fixed target--competitor pair \((y_i^+,y_i^-)\) and its eligibility status.
\end{algorithmic}
\end{algorithm}

\begin{table*}[t]
\centering
\renewcommand{\arraystretch}{0.91}
\footnotesize
\setlength{\tabcolsep}{3pt}
\begin{tabular*}{\textwidth}{@{\extracolsep{\fill}}llrrrrrrr@{}}
\toprule
Model & Dataset & Train \(n\) & Used & Excl. & \(k=0\) & wrong \(<2\) & \(k=10\) & no wrong \\
\midrule
Qwen3 & MuSiQue & 19,938 & 1,219 & 18,719 & 14,050 & 221 & 4,448 & 0 \\
Qwen3 & TriviaQA-RC & 20,000 & 953 & 19,047 & 5,062 & 199 & 13,785 & 1 \\
Qwen3 & SQuAD 1.1 & 20,000 & 935 & 19,065 & 5,899 & 196 & 12,970 & 0 \\
Qwen3 & HotpotQA & 20,000 & 939 & 19,061 & 5,537 & 177 & 13,347 & 0 \\
Qwen3 & TriviaQA-QOnly & 20,000 & 2,163 & 17,837 & 10,335 & 492 & 7,010 & 0 \\
Qwen3 & NQ-Open & 20,000 & 1,243 & 18,757 & 15,960 & 292 & 2,504 & 1 \\
Qwen3 & FreebaseQA & 20,000 & 2,342 & 17,658 & 8,442 & 575 & 8,641 & 0 \\
Llama & MuSiQue & 19,938 & 4,414 & 15,524 & 10,905 & 934 & 3,685 & 0 \\
Llama & TriviaQA-RC & 20,000 & 2,630 & 17,370 & 3,433 & 773 & 13,164 & 0 \\
Llama & SQuAD 1.1 & 20,000 & 3,326 & 16,674 & 4,856 & 799 & 11,019 & 0 \\
Llama & HotpotQA & 20,000 & 3,386 & 16,614 & 4,785 & 880 & 10,949 & 0 \\
Llama & TriviaQA-QOnly & 20,000 & 3,532 & 16,468 & 7,076 & 1,330 & 8,060 & 2 \\
Llama & NQ-Open & 20,000 & 2,832 & 17,168 & 14,064 & 835 & 2,269 & 0 \\
Llama & FreebaseQA & 20,000 & 5,793 & 14,207 & 4,972 & 3,345 & 5,890 & 0 \\
Gemma & MuSiQue & 19,938 & 2,646 & 17,292 & 10,222 & 680 & 6,390 & 0 \\
Gemma & TriviaQA-RC & 20,000 & 1,390 & 18,610 & 3,451 & 360 & 14,797 & 2 \\
Gemma & SQuAD 1.1 & 20,000 & 1,777 & 18,223 & 4,971 & 404 & 12,848 & 0 \\
Gemma & HotpotQA & 20,000 & 1,951 & 18,049 & 4,533 & 376 & 13,140 & 0 \\
Gemma & TriviaQA-QOnly & 20,000 & 2,308 & 17,692 & 6,874 & 677 & 10,137 & 4 \\
Gemma & NQ-Open & 20,000 & 1,911 & 18,089 & 13,718 & 492 & 3,877 & 2 \\
Gemma & FreebaseQA & 20,000 & 2,330 & 17,670 & 4,450 & 645 & 12,575 & 0 \\
\bottomrule
\end{tabular*}
\caption{Training-pair eligibility and exclusion breakdown across all 21 model--dataset pools. ``Used'' denotes questions yielding both a reachable target (\(1 \le k_{\mathrm{correct}} \le 9\)) and a recurrent incorrect competitor (frequency \(\ge 2\)).}
\label{tab:pair-eligibility-exclusions}
\end{table*}

Specifically, the ten sampled outputs for a training question are normalized by the benchmark's official text canonicalizer and grouped into equivalence branches. For teacher-forced scoring, the target string \(y_i^+\) is resolved deterministically to the first official reference alias rather than copying a stochastic generation. Among incorrect branches (excluding empty strings), candidates are ranked by descending frequency, then earliest pass index, and finally lexicographical canonical order; the earliest-pass generation from the dominant wrong branch is retained as the recurrent competitor \(y_i^-\) provided that branch appears at least twice among the ten samples. Questions that are uniformly unsolved (\(k_{\mathrm{correct}}=0\)), already saturated (\(k_{\mathrm{correct}}=10\)), or lack a repeated wrong answer (\(\text{wrong}<2\)) are excluded from direction estimation (Table~\ref{tab:pair-eligibility-exclusions}), though held-out evaluation is always conducted over the entire unfiltered evaluation split.

\subsection{Evaluation Metrics and Statistical Inference}
\label{app:metrics}

All held-out predictions are scored at the question level using official benchmark evaluators (exact match and token F1 for MuSiQue, TriviaQA-RC, SQuAD~1.1, HotpotQA, and TriviaQA-QOnly; exact alias accuracy for NQ-Open and FreebaseQA, supplemented by BestF1@10 as a continuous token-overlap diagnostic). Alongside our primary metric \pass{} (whether at least one of the ten generations matches an official reference), we report three complementary behavioral metrics: \branchacc{} (mean accuracy across all ten generations of a question), canonicalized majority-vote accuracy (MV, breaking ties by earliest pass index), and single-sample accuracy at the prespecified first seed (Fixed, seed~11). Question-level transitions in \pass{} are summarized by Save (\(S\), baseline fails and method succeeds), Damage (\(D\), baseline succeeds and method fails), and Net gain (\(N = S - D\)).

Because the ten generations of a question share the same input prompt and intervened KV cache, all confidence intervals resample \emph{questions} (carrying all ten generations and compared arms together as a paired unit) rather than individual generations. Primary \mbcc{}--BL comparisons use 10,000-replicate paired percentile bootstrap intervals (2.5th and 97.5th percentiles), while matched-control (EAD, PRS) and auxiliary-metric intervals use 5,000 paired question replicates. Cross-dataset aggregate intervals resample canonical question clusters within each benchmark so that all three models are resampled jointly on shared questions.

\subsection{Direction Estimation and Layer-Window Selection}
\label{app:layer-selection}

Let \(h^{\mathrm{prompt}}_{i,l}\) denote the post-block residual state at the final prompt token (index \(p-1\) for prompt length \(p\)) at decoder layer \(l\). Under teacher forcing of string \(y_i^s\) (\(s \in \{+,-\} \)) over answer-token positions \(\mathcal{T}_i^s\) (excluding prompt tokens and terminal EOS), \(h^s_{i,1,l}\) is the post-block state at the first answer token and \(\bar h^{s,\mathrm{ans}}_{i,l}\) is the mean state over \(\mathcal{T}_i^s\), yielding the early displacement \(\Delta h^s_{i,l} = h^s_{i,1,l} - h^{\mathrm{prompt}}_{i,l}\) and endpoint residual \(r^{s,\mathrm{end}}_{i,l} = \bar h^{s,\mathrm{ans}}_{i,l} - h^{\mathrm{prompt}}_{i,l}\).

Varying only \(h^{\mathrm{prompt}}_{i,l} = h\) at layer \(l\) with all model weights \(\theta\) frozen, the length-normalized log-likelihood margin is \(M_{i,l}(h) = S_{i,l}^+(h) - S_{i,l}^-(h)\), where \(S_{i,l}^s(h) = |\mathcal{T}_i^s|^{-1} \sum_{t\in\mathcal{T}_i^s} \log p_\theta(y_{i,t}^s \mid x_i, y_{i,<t}^s; h^{\mathrm{prompt}}_{i,l} = h)\). \mbcc{} extracts \(g_{i,l} = \nabla_h M_{i,l}(h)|_{h=h^{\mathrm{prompt}}_{i,l}}\) (discarding numerically degenerate rows with \(\|g_{i,l}\|_2 \le 10^{-12}\)), normalizes each example \(u_{i,l} = g_{i,l}/\|g_{i,l}\|_2\), averages \(m_l = N^{-1}\sum_i u_{i,l}\), and re-normalizes \(\hat m_l = m_l/\|m_l\|_2\).
The two representation-derived controls use the exact same eligible training pairs: EAD replaces \(g_{i,l}\) with the paired endpoint difference \(\Delta r^{\mathrm{end}}_{i,l} = r^{+,\mathrm{end}}_{i,l} - r^{-,\mathrm{end}}_{i,l}\) under identical two-stage unit normalization, while PRS fits an \(\ell_2\)-regularized logistic regression classifier (with intercept, unstandardized residual features, and \(C \in \{0.01, 0.1, 1.0\}\) selected via five-fold question-grouped cross-validation maximizing mean AUROC, breaking ties within \(10^{-12}\) toward smaller \(C\)) and exports the L2-normalized weight vector after refitting on the full training pool. One-sided objective ablations replace \(g_{i,l}\) with \(g_{i,l}^+ = \nabla_h S_{i,l}^+\) (target-only) or \(g_{i,l}^- = -\nabla_h S_{i,l}^-\) (competitor-only) prior to the same nonlinear normalization pipeline.

\paragraph{Dual-high layer-window selection and tie-breaking.}
To choose a contiguous five-layer intervention window \(W^*\) per model using training-pool geometry alone (without observing any intervention outcome), we compute the directional stability index \(\mathrm{DSI}_{x,d}(l) = \|N_d^{-1}\sum_{i=1}^{N_d} u_{i,l}^{x,d}\|_2 / \operatorname{median}_i \|u_{i,l}^{x,d}\|_2\) for \(u_{i,l}^{x,d} = x_{i,l}^{+,d} - x_{i,l}^{-,d}\) and \(x \in \{\Delta h, r_{\mathrm{end}}\}\) across the four context-grounded training datasets \(d \in \mathcal{D}_{\mathrm{ctx}}\) (setting \(\mathrm{DSI}_{x,d}(l)=0\) if the median norm is at most \(10^{-12}\)). Curves are aggregated with pair-count weights \(w_d = N_d / \sum_{d'} N_{d'}\) (Table~\ref{tab:layer-selection-weights}), separately max-normalized as \(\widetilde{\mathrm{DSI}}_x(l) = A_x(l) / (\max_{l'} A_x(l') + 10^{-12})\), and scored over candidate five-layer windows via \(\operatorname{score}(W) = \frac{1}{5}\sum_{l\in W} \min\{ \widetilde{\mathrm{DSI}}_{\Delta h}(l), \widetilde{\mathrm{DSI}}_{r_{\mathrm{end}}}(l) \}\) (Eq.~\eqref{eq:window_selection}).
If two candidate windows tie in score, ties are broken deterministically in order by: (1) larger window-mean geometric average \(\sqrt{\widetilde{\mathrm{DSI}}_{\Delta h}(l)\widetilde{\mathrm{DSI}}_{r_{\mathrm{end}}}(l)}\), (2) larger window-mean \(\widetilde{\mathrm{DSI}}_{r_{\mathrm{end}}}(l)\), (3) larger window-mean \(\widetilde{\mathrm{DSI}}_{\Delta h}(l)\), and (4) earlier starting layer index. In practice, unique global maxima were obtained for all three architectures with no ties (Table~\ref{tab:layer-selection-audit}): layers 17--21 for Qwen3-8B, 8--12 for Llama-3.1-8B-Instruct, and 26--30 for Gemma-2-9B-it.

\begin{table}[t]
\centering
\footnotesize
\setlength{\tabcolsep}{2.5pt}
\begin{tabular*}{\columnwidth}{@{\extracolsep{\fill}}lrrrrr@{}}
\toprule
Model & \shortstack{Train\\pairs} & \shortstack{MuSiQue\\wt.} & \shortstack{TQA-RC\\wt.} & \shortstack{SQuAD\\wt.} & \shortstack{HotpotQA\\wt.} \\
\midrule
Qwen3-8B & 4,046 & 30.13\% & 23.55\% & 23.11\% & 23.21\% \\
\shortstack[l]{Llama-3.1-\\8B} & 13,756 & 32.09\% & 19.12\% & 24.18\% & 24.61\% \\
\shortstack[l]{Gemma-2-\\9B-it} & 7,764 & 34.08\% & 17.90\% & 22.89\% & 25.13\% \\
\bottomrule
\end{tabular*}
\caption{Retained training-pair counts and aggregation weights (\(w_d\) in Eq.~\eqref{eq:dsi_aggregate}) across the four context-grounded datasets.}
\label{tab:layer-selection-weights}
\end{table}

\begin{table*}[t]
\centering
\small
\setlength{\tabcolsep}{3pt}
\begin{tabular}{p{0.13\textwidth}p{0.12\textwidth}p{0.12\textwidth}p{0.14\textwidth}p{0.11\textwidth}p{0.12\textwidth}p{0.13\textwidth}}
\toprule
Model & Winning window & Score & Runner-up & Margin & Rel. margin & Search space \\
\midrule
Qwen3-8B & 17--21 & 0.953626 & 16--20 & 0.001289 & 0.135\% & 36 layers, 32 windows \\
Llama-3.1-8B & 8--12 & 0.926262 & 9--13 & 0.001101 & 0.119\% & 32 layers, 28 windows \\
Gemma-2-9B-it & 26--30 & 0.881566 & 27--31 & 0.000781 & 0.089\% & 42 layers, 38 windows \\
\bottomrule
\end{tabular}
\caption{Train-only five-layer window selection under the dual-high DSI criterion in Eq.~(14), showing the top-scoring contiguous window and runner-up for each model.}
\label{tab:layer-selection-audit}
\end{table*}

\subsection{Prefill-Only Intervention Procedure}
\label{app:intervention}

Algorithm~\ref{alg:heldout-intervention} details held-out inference. During the single prompt-prefill forward pass for an evaluation question, a forward hook at each layer \(l \in W^*\) casts the final prompt-token residual \(h^{\mathrm{prompt}}_{i,l}\) to float32, computes its Euclidean norm, applies the relative-additive shift \(\tilde h^{\mathrm{prompt}}_{i,l} = h^{\mathrm{prompt}}_{i,l} + \eta_l \|h^{\mathrm{prompt}}_{i,l}\|_2 \hat m_l\) with uniform layer dose \(\eta_l = 0.04\) (total budget \(\eta_{\mathrm{tot}} = 0.20\)), and casts back to bfloat16. All hooks are then inactive throughout autoregressive decoding: the ten seeded continuations branch directly from the shared, intervened prompt KV cache, requiring only five prompt-final residual updates during prefill and zero per-token steering overhead during autoregressive decoding.

\begin{algorithm}[tb]
\caption{Held-Out Intervention and Decoding}
\label{alg:heldout-intervention}
\begin{algorithmic}[1]
\STATE \textbf{Input:} rendered prompt, frozen unit direction \(\hat m_l\), selected window \(W\), seeds \(\{11,22,33,44,55,66,77,88,99,110\}\), total budget 0.20.
\STATE During prompt prefill, hook the prompt-final post-block residual state for each \(l\in W\).
\STATE Apply \(\tilde h^{\mathrm{prompt}}_{i,l}=h^{\mathrm{prompt}}_{i,l}+0.04\|h^{\mathrm{prompt}}_{i,l}\|_2\hat m_l\) once per selected layer.
\STATE Reuse the prefill KV cache for the ten explicit seed continuations and continue generation without further intervention hooks.
\STATE Score each generation with the frozen scorer and align baseline/intervention by question, pass index, and seed.
\end{algorithmic}
\end{algorithm}

\section{Extended Main Results and Readout--Control Analysis}
\label{app:main-controls}

\subsection{Complete Context-Grounded Results and Confidence Intervals}
\label{app:mbcc-main-results}

Tables~\ref{tab:mbcc-main-results} and~\ref{tab:mbcc-auxiliary-results} provide the full statistical breakdown behind Table~\ref{tab:main_results} in the main text across all 12 context-grounded model--dataset combinations. \mbcc{} yields positive \pass{} gains in all 12 settings, with 95\% paired bootstrap confidence intervals excluding zero in 11/12 cases (the sole exception being Gemma on TriviaQA-RC, where baseline \pass{} is already 81.8\%). Pooled across all 25,251 evaluation instances, \mbcc{} rescues 1,160 baseline-unsolved questions while losing 433, for a net gain of \(+727\) solved questions (\(+2.80\) pp equal-setting macro average; \(+2.88\) pp question-weighted average). Crucially, Table~\ref{tab:mbcc-auxiliary-results} confirms that improvements extend consistently across \branchacc{} (\(+2.3\) pp cluster-weighted, 95\% CI \([+2.1, +2.6]\)), majority voting (\(+2.4\) pp \([+2.1, +2.8]\)), fixed-seed sampled accuracy at seed~11 (\(+2.3\) pp \([+2.0, +2.6]\), under \(T=0.7\), top-\(p=0.95\)), and BestF1@10 (\(+2.9\) pp \([+2.6, +3.2]\)), demonstrating that prefill correction shifts overall answer probability mass toward the target rather than merely perturbing tail diversity.

\begin{table*}[t]
\centering
\renewcommand{\arraystretch}{0.91}
\footnotesize
\setlength{\tabcolsep}{3pt}
\begin{tabular*}{\textwidth}{@{\extracolsep{\fill}}llrrrrrrr@{}}
\toprule
Model & Dataset & \(n\) & BL \pass{} & \mbcc{} \pass{} & \(\Delta\) pp [95\% CI] & S/D/N & \(\Delta\)\branchacc{} & \(\Delta\)BestF1 \\
\midrule
Qwen3 & MuSiQue & 2,417 & 26.4 & 33.1 & +6.7 [+5.1,+8.2] & 266/105/+161 & +5.2 & +7.9 \\
Qwen3 & TriviaQA-RC & 2,000 & 73.3 & 75.6 & +2.4 [+1.4,+3.4] & 77/30/+47 & +1.5 & +2.0 \\
Qwen3 & SQuAD & 2,000 & 82.5 & 87.6 & +5.1 [+3.9,+6.2] & 130/29/+101 & +5.0 & +2.6 \\
Qwen3 & HotpotQA & 2,000 & 55.9 & 58.2 & +2.3 [+1.0,+3.5] & 103/58/+45 & +1.7 & +1.8 \\
Llama & MuSiQue & 2,417 & 39.6 & 43.2 & +3.6 [+2.4,+4.9] & 170/82/+88 & +1.2 & +6.7 \\
Llama & TriviaQA-RC & 2,000 & 81.2 & 83.5 & +2.3 [+1.5,+3.0] & 57/12/+45 & +1.0 & +1.6 \\
Llama & SQuAD & 2,000 & 88.6 & 90.5 & +2.0 [+1.1,+2.9] & 64/25/+39 & +2.7 & +1.3 \\
Llama & HotpotQA & 2,000 & 62.0 & 66.1 & +4.1 [+2.9,+5.2] & 111/30/+81 & +4.1 & +3.9 \\
Gemma & MuSiQue & 2,417 & 42.7 & 45.6 & +2.9 [+2.0,+3.8] & 99/28/+71 & +2.2 & +2.9 \\
Gemma & TriviaQA-RC & 2,000 & 81.8 & 82.3 & +0.5 [$-$0.1,+1.1] & 21/12/+9 & $-$0.2 & +0.5 \\
Gemma & SQuAD & 2,000 & 89.0 & 89.7 & +0.7 [+0.1,+1.2] & 26/13/+13 & +1.2 & +0.4 \\
Gemma & HotpotQA & 2,000 & 62.4 & 63.7 & +1.4 [+0.7,+2.1] & 36/9/+27 & +1.9 & +1.2 \\
\bottomrule
\end{tabular*}
\caption{Complete \mbcc{} results across the 12 context-grounded model--dataset settings, including paired 95\% bootstrap confidence intervals for \(\Delta\pass{}\), alongside \(\Delta\branchacc{}\) and \(\Delta\)BestF1@10.}
\label{tab:mbcc-main-results}
\end{table*}

\begin{table*}[t]
\centering
\footnotesize
\renewcommand{\arraystretch}{0.93}
\setlength{\tabcolsep}{2pt}
\textit{Panel A: absolute auxiliary scores, shown as BL\(\to\)\mbcc{} percentages.}\par\smallskip
\begin{tabular*}{\textwidth}{@{\extracolsep{\fill}}L{0.08\textwidth}L{0.12\textwidth}C{0.18\textwidth}C{0.18\textwidth}C{0.18\textwidth}C{0.18\textwidth}@{}}
\toprule
Model & Dataset & BranchAcc & MV & Fixed & BestF1 \\
\midrule
Qwen3 & MuSiQue & \(22.5\!\to\!27.7\) & \(22.5\!\to\!27.8\) & \(22.5\!\to\!27.9\) & \(37.9\!\to\!45.8\) \\
Qwen3 & TriviaQA-RC & \(70.4\!\to\!71.9\) & \(70.3\!\to\!72.3\) & \(70.3\!\to\!72.2\) & \(79.8\!\to\!81.8\) \\
Qwen3 & SQuAD & \(79.4\!\to\!84.4\) & \(79.5\!\to\!84.5\) & \(79.5\!\to\!84.5\) & \(91.4\!\to\!94.0\) \\
Qwen3 & HotpotQA & \(52.9\!\to\!54.5\) & \(52.9\!\to\!54.4\) & \(52.9\!\to\!54.4\) & \(69.8\!\to\!71.6\) \\
Llama & MuSiQue & \(27.9\!\to\!29.1\) & \(28.3\!\to\!30.3\) & \(28.5\!\to\!29.5\) & \(50.5\!\to\!57.2\) \\
Llama & TriviaQA-RC & \(74.6\!\to\!75.7\) & \(75.5\!\to\!76.8\) & \(75.3\!\to\!76.3\) & \(86.0\!\to\!87.6\) \\
Llama & SQuAD & \(80.0\!\to\!82.7\) & \(81.2\!\to\!84.0\) & \(81.1\!\to\!83.5\) & \(94.0\!\to\!95.3\) \\
Llama & HotpotQA & \(50.6\!\to\!54.7\) & \(51.1\!\to\!55.2\) & \(51.1\!\to\!55.2\) & \(74.6\!\to\!78.5\) \\
Gemma & MuSiQue & \(35.4\!\to\!37.6\) & \(35.8\!\to\!37.8\) & \(35.8\!\to\!37.8\) & \(53.2\!\to\!56.1\) \\
Gemma & TriviaQA-RC & \(77.6\!\to\!77.4\) & \(77.7\!\to\!77.6\) & \(77.5\!\to\!77.2\) & \(86.5\!\to\!87.1\) \\
Gemma & SQuAD & \(83.8\!\to\!85.0\) & \(84.4\!\to\!85.7\) & \(83.6\!\to\!84.9\) & \(94.9\!\to\!95.3\) \\
Gemma & HotpotQA & \(56.6\!\to\!58.5\) & \(57.0\!\to\!58.8\) & \(56.8\!\to\!58.7\) & \(75.3\!\to\!76.5\) \\
\bottomrule
\end{tabular*}
\par\medskip
\textit{Panel B: paired differences, \mbcc{}--BL, in percentage points with 95\% CIs.}\par\smallskip
\begin{tabular*}{\textwidth}{@{\extracolsep{\fill}}L{0.08\textwidth}L{0.12\textwidth}C{0.18\textwidth}C{0.18\textwidth}C{0.18\textwidth}C{0.18\textwidth}@{}}
\toprule
Model & Dataset & \(\Delta\)BranchAcc & \(\Delta\)MV & \(\Delta\)Fixed & \(\Delta\)BestF1 \\
\midrule
Qwen3 & MuSiQue & +5.2 [+3.9,+6.5] & +5.3 [+3.8,+6.7] & +5.3 [+3.9,+6.8] & +7.9 [+6.5,+9.4] \\
Qwen3 & TriviaQA-RC & +1.5 [+0.6,+2.4] & +2.0 [+1.0,+3.0] & +1.9 [+0.9,+2.9] & +2.0 [+1.1,+2.8] \\
Qwen3 & SQuAD & +5.0 [+3.9,+6.1] & +5.1 [+3.8,+6.3] & +5.0 [+3.8,+6.2] & +2.6 [+1.9,+3.3] \\
Qwen3 & HotpotQA & +1.7 [+0.5,+2.8] & +1.5 [+0.2,+2.6] & +1.5 [+0.3,+2.8] & +1.8 [+0.6,+2.9] \\
Llama & MuSiQue & +1.2 [+0.3,+2.0] & +1.9 [+0.7,+3.1] & +1.0 [$-$0.2,+2.3] & +6.7 [+5.6,+7.7] \\
Llama & TriviaQA-RC & +1.0 [+0.5,+1.6] & +1.3 [+0.4,+2.1] & +1.0 [+0.2,+1.9] & +1.6 [+1.0,+2.3] \\
Llama & SQuAD & +2.7 [+1.9,+3.6] & +2.8 [+1.6,+3.9] & +2.4 [+1.2,+3.6] & +1.3 [+0.7,+1.9] \\
Llama & HotpotQA & +4.1 [+3.3,+5.0] & +4.2 [+2.9,+5.4] & +4.1 [+2.9,+5.3] & +3.9 [+3.0,+4.9] \\
Gemma & MuSiQue & +2.2 [+1.6,+2.8] & +2.0 [+1.1,+2.9] & +2.0 [+1.2,+2.9] & +2.9 [+2.1,+3.6] \\
Gemma & TriviaQA-RC & $-$0.2 [$-$0.5,+0.1] & $-$0.1 [$-$0.7,+0.5] & $-$0.3 [$-$0.9,+0.4] & +0.5 [+0.1,+1.0] \\
Gemma & SQuAD & +1.2 [+0.7,+1.7] & +1.3 [+0.5,+1.9] & +1.3 [+0.5,+2.0] & +0.4 [+0.1,+0.8] \\
Gemma & HotpotQA & +1.9 [+1.3,+2.5] & +1.9 [+1.1,+2.6] & +2.0 [+1.1,+2.8] & +1.2 [+0.7,+1.8] \\
\bottomrule
\end{tabular*}
\caption{Auxiliary absolute scores and paired differences for the 12 context-grounded settings. Absolute scores are percentages; differences are \mbcc{}--BL percentage points. Intervals are pointwise 95\% paired question bootstrap intervals and are not adjusted for multiple comparisons. MV is majority vote over normalized answers; Fixed is seed 11 / pass index 0.}
\label{tab:mbcc-auxiliary-results}
\end{table*}

\subsection{Endpoint Activation Difference (EAD) Comparison}
\label{app:ead}

Table~\ref{tab:ead-results} reports full held-out evaluation for Endpoint Activation Difference (EAD), our CAA-style representation-contrast baseline deployed under the exact same training pairs, five-layer windows, prompt-final hook site, and \(\eta_{\mathrm{tot}}=0.20\) budget. Across the 12 settings, EAD produces a near-zero macro change of \(+0.21\) pp in \pass{}, whereas \mbcc{} outperforms EAD in all 12 settings by \(+2.59\) pp on macro average (10/12 paired 95\% confidence intervals strictly above zero). This direct contrast shows that the average displacement separating target and competitor trajectories after answers are generated does not point in the direction needed to steer the pre-generation prompt state.

\begin{table*}[t]
\centering
\renewcommand{\arraystretch}{0.91}
\footnotesize
\setlength{\tabcolsep}{3pt}
\begin{tabular*}{\textwidth}{@{\extracolsep{\fill}}llrrrrrrr@{}}
\toprule
Model & Dataset & \(n\) & BL & EAD & \mbcc{} & EAD--BL pp & \mbcc{}--EAD pp [95\% CI] & EAD \branchacc{} \\
\midrule
Qwen3 & MuSiQue & 2,417 & 26.44 & 27.02 & 33.10 & +0.58 & +6.08 [4.59, 7.57] & 23.2 \\
Qwen3 & TriviaQA-RC & 2,000 & 73.25 & 73.80 & 75.60 & +0.55 & +1.80 [0.80, 2.80] & 70.7 \\
Qwen3 & SQuAD & 2,000 & 82.50 & 83.15 & 87.55 & +0.65 & +4.40 [3.25, 5.65] & 80.2 \\
Qwen3 & HotpotQA & 2,000 & 55.90 & 55.85 & 58.15 & $-$0.05 & +2.30 [1.05, 3.55] & 52.7 \\
Llama & MuSiQue & 2,417 & 39.55 & 39.39 & 43.19 & $-$0.17 & +3.81 [2.52, 5.09] & 27.9 \\
Llama & TriviaQA-RC & 2,000 & 81.20 & 81.65 & 83.45 & +0.45 & +1.80 [1.00, 2.65] & 74.7 \\
Llama & SQuAD & 2,000 & 88.55 & 88.75 & 90.50 & +0.20 & +1.75 [0.85, 2.65] & 79.9 \\
Llama & HotpotQA & 2,000 & 62.00 & 62.30 & 66.05 & +0.30 & +3.75 [2.65, 4.85] & 50.8 \\
Gemma & MuSiQue & 2,417 & 42.66 & 42.45 & 45.59 & $-$0.21 & +3.14 [2.23, 4.05] & 35.4 \\
Gemma & TriviaQA-RC & 2,000 & 81.80 & 82.00 & 82.25 & +0.20 & +0.25 [$-$0.30, 0.80] & 77.8 \\
Gemma & SQuAD & 2,000 & 89.00 & 89.10 & 89.65 & +0.10 & +0.55 [$-$0.05, 1.15] & 84.2 \\
Gemma & HotpotQA & 2,000 & 62.35 & 62.30 & 63.70 & $-$0.05 & +1.40 [0.75, 2.05] & 56.5 \\
\bottomrule
\end{tabular*}
\caption{EAD held-out results under the matched intervention protocol. BL, EAD, and \mbcc{} are absolute \pass{} percentages; the final EAD \branchacc{} column is also an absolute percentage. \(\mbcc{}-\mathrm{EAD}\) intervals use 5,000 paired question-level bootstrap replicates.}
\label{tab:ead-results}
\end{table*}

\subsection{Probe-Based Residual Steering (PRS) and Surface-Feature Shortcuts}
\label{app:prs-training}

To understand why high linear probe accuracy on answer states fails to translate into effective pre-generation control (\textbf{Q2}), Table~\ref{tab:prs-auroc-audit} pairs the grouped out-of-fold AUROC of our logistic endpoint probes (PRS) with a surface-feature shortcut analysis, while Table~\ref{tab:prs-results} reports held-out generation performance when steering along the resulting probe weights.

In Table~\ref{tab:prs-auroc-audit}, linear probes separate target from competitor endpoint residuals with window-mean AUROCs between 0.728 and 1.000 across all 12 pools (reaching 1.000 across all four Gemma benchmarks). To test how much of this separability can be explained by superficial lexical properties rather than abstract correctness, we evaluate single-feature predictors on the identical grouped cross-validation folds: scalar features (answer token length, trailing punctuation) are scored directly, and categorical features (normalized answer string, complete tokenized answer sequence, first token, and last token) are scored via Laplace-smoothed out-of-fold training target rates \((n_+ + \bar y_{\mathrm{train}})/(n+1)\), orienting AUC as \(\max(\mathrm{AUC}, 1-\mathrm{AUC})\). In four settings---including all three MuSiQue pools---surface identity alone attains \(\mathrm{AUC} \ge 0.80\) (up to 0.958), reflecting the fact that specific answer strings recur asymmetrically as targets or competitors. Even in the eight settings where surface predictors remain modest (\(\mathrm{AUC} \in [0.554, 0.730]\)) while neural probe AUROC ranges from 0.728 to 1.000, deploying PRS at the prompt-final state yields only \(+0.04\) pp macro change in \pass{} (0/12 intervals excluding zero; Table~\ref{tab:prs-results}), trailing \mbcc{} by \(+2.76\) pp macro (12/12 positive, 10/12 CIs above zero). Together, Tables~\ref{tab:ead-results}--\ref{tab:prs-results} isolate a fundamental readout--control gap: directions that linearly classify post-hoc answer representations capture outcome signatures that have already unfolded, whereas pre-generation control requires sensitivity to how prompt-final perturbations change relative branch likelihoods.

\begin{table*}[t]
\centering
\renewcommand{\arraystretch}{0.91}
\footnotesize
\setlength{\tabcolsep}{3pt}
\begin{tabular*}{\textwidth}{@{\extracolsep{\fill}}llrrrrp{0.16\textwidth}c@{}}
\toprule
Model & Dataset & Pairs & Max AUROC & Window range & Window mean & Surface feature / AUC & \(\ge 0.80\) \\
\midrule
Qwen3 & MuSiQue & 1,219 & 0.864 & 0.851--0.864 & 0.858 & norm. answer / 0.854 & Yes \\
Qwen3 & TriviaQA-RC & 953 & 0.932 & 0.923--0.932 & 0.927 & last token / 0.588 & No \\
Qwen3 & SQuAD & 935 & 0.732 & 0.724--0.732 & 0.728 & last token / 0.554 & No \\
Qwen3 & HotpotQA & 939 & 0.787 & 0.751--0.781 & 0.769 & tokenized-answer identity / 0.591 & No \\
Llama & MuSiQue & 4,414 & 0.906 & 0.902--0.906 & 0.904 & tokenized-answer identity / 0.947 & Yes \\
Llama & TriviaQA-RC & 2,630 & 0.932 & 0.919--0.932 & 0.926 & last token / 0.648 & No \\
Llama & SQuAD & 3,326 & 0.896 & 0.887--0.893 & 0.890 & trailing punct. / 0.730 & No \\
Llama & HotpotQA & 3,386 & 0.866 & 0.822--0.866 & 0.846 & tokenized-answer identity / 0.615 & No \\
Gemma & MuSiQue & 2,646 & 1.000 & 1.000--1.000 & 1.000 & tokenized-answer identity / 0.958 & Yes \\
Gemma & TriviaQA-RC & 1,390 & 1.000 & 1.000--1.000 & 1.000 & token length / 0.639 & No \\
Gemma & SQuAD & 1,777 & 1.000 & 1.000--1.000 & 1.000 & token length / 0.653 & No \\
Gemma & HotpotQA & 1,951 & 1.000 & 1.000--1.000 & 1.000 & tokenized-answer identity / 0.830 & Yes \\
\bottomrule
\end{tabular*}
\caption{Linear probe decodability (grouped out-of-fold AUROC) for PRS versus the strongest single answer-surface predictor in each training pool. Window columns summarize the five selected intervention layers; the final column flags settings where a surface-form feature alone achieves \(\mathrm{AUC}\ge 0.80\).}
\label{tab:prs-auroc-audit}
\end{table*}

\begin{table*}[t]
\centering
\renewcommand{\arraystretch}{0.91}
\footnotesize
\setlength{\tabcolsep}{3pt}
\begin{tabular*}{\textwidth}{@{\extracolsep{\fill}}llrrrrrrr@{}}
\toprule
Model & Dataset & \(n\) & BL & PRS & \mbcc{} & PRS--BL pp [95\% CI] & \mbcc{}--PRS pp [95\% CI] & PRS \branchacc{} \\
\midrule
Qwen3 & MuSiQue & 2,417 & 26.44 & 26.56 & 33.10 & +0.12 [$-$0.37, 0.62] & +6.54 [5.01, 8.07] & 22.7 \\
Qwen3 & TriviaQA-RC & 2,000 & 73.25 & 73.20 & 75.60 & $-$0.05 [$-$0.50, 0.40] & +2.40 [1.35, 3.45] & 70.4 \\
Qwen3 & SQuAD & 2,000 & 82.50 & 82.75 & 87.55 & +0.25 [$-$0.20, 0.70] & +4.80 [3.55, 6.05] & 79.6 \\
Qwen3 & HotpotQA & 2,000 & 55.90 & 55.75 & 58.15 & $-$0.15 [$-$0.65, 0.35] & +2.40 [1.15, 3.65] & 52.6 \\
Llama & MuSiQue & 2,417 & 39.55 & 39.43 & 43.19 & $-$0.12 [$-$0.58, 0.33] & +3.76 [2.48, 5.05] & 28.0 \\
Llama & TriviaQA-RC & 2,000 & 81.20 & 81.30 & 83.45 & +0.10 [$-$0.20, 0.40] & +2.15 [1.35, 3.00] & 74.6 \\
Llama & SQuAD & 2,000 & 88.55 & 88.55 & 90.50 & +0.00 [$-$0.30, 0.30] & +1.95 [1.00, 2.90] & 80.1 \\
Llama & HotpotQA & 2,000 & 62.00 & 62.05 & 66.05 & +0.05 [$-$0.30, 0.45] & +4.00 [2.85, 5.15] & 50.6 \\
Gemma & MuSiQue & 2,417 & 42.66 & 42.57 & 45.59 & $-$0.08 [$-$0.46, 0.29] & +3.02 [2.15, 3.93] & 35.4 \\
Gemma & TriviaQA-RC & 2,000 & 81.80 & 82.15 & 82.25 & +0.35 [$-$0.05, 0.80] & +0.10 [$-$0.40, 0.65] & 77.7 \\
Gemma & SQuAD & 2,000 & 89.00 & 89.05 & 89.65 & +0.05 [$-$0.15, 0.25] & +0.60 [0.00, 1.20] & 83.9 \\
Gemma & HotpotQA & 2,000 & 62.35 & 62.30 & 63.70 & $-$0.05 [$-$0.40, 0.25] & +1.40 [0.75, 2.05] & 56.4 \\
\bottomrule
\end{tabular*}
\caption{PRS held-out correction across all 12 context-grounded settings. BL, PRS, and \mbcc{} are absolute \pass{} percentages; the final PRS \branchacc{} column is also an absolute percentage. Direct-comparison intervals use 5,000 paired question-level bootstrap replicates.}
\label{tab:prs-results}
\end{table*}

\subsection{Comparison with Objective- and Attribution-Based Steering (BiPO and GrAInS)}
\label{app:bipo-grains}

\begin{table*}[t]
\centering
\small
\setlength{\tabcolsep}{3.2pt}
\begin{tabular*}{\textwidth}{@{\extracolsep{\fill}}lrrrcccc@{}}
\toprule
& \multicolumn{3}{c}{\pass{} (\%)} & \multicolumn{2}{c}{BiPO $-$ \mbcc{} (pp [95\% CI])} & \multicolumn{2}{c}{GrAInS $-$ \mbcc{} (pp [95\% CI])} \\
\cmidrule(lr){2-4}\cmidrule(lr){5-6}\cmidrule(l){7-8}
Model & GrAInS & \mbcc{} & BiPO & $\Delta$\pass{} & $\Delta$\branchacc{} & $\Delta$\pass{} & $\Delta$\branchacc{} \\
\midrule
Qwen3-8B & 27.27 & 33.10 & 34.80 & $+1.70$ [$+0.25$, $+3.23$] & $+4.42$ [$+3.11$, $+5.74$] & $-5.83$ [$-7.36$, $-4.34$] & $-4.51$ [$-5.80$, $-3.26$] \\
Llama-3.1-8B & 39.26 & 43.19 & 44.97 & $+1.78$ [$+0.91$, $+2.69$] & $+1.84$ [$+1.41$, $+2.27$] & $-3.93$ [$-5.25$, $-2.61$] & $-1.22$ [$-2.10$, $-0.36$] \\
Gemma-2-9B-it & 42.99 & 45.59 & 44.64 & $-0.95$ [$-1.70$, $-0.21$] & $-1.18$ [$-1.57$, $-0.79$] & $-2.61$ [$-3.48$, $-1.78$] & $-2.04$ [$-2.61$, $-1.50$] \\
\bottomrule
\end{tabular*}
\caption{Matched-interface comparison against adapted GrAInS and BiPO on MuSiQue (2,417 dev questions $\times$ 10 seeds; prefill-only post-block injection on the shared 0-based windows 17--21 / 8--12 / 26--30 with $\eta_l=0.04$, $\eta_{\mathrm{tot}}=0.20$). Paired differences are computed from unrounded statistics with 5,000-replicate question-level percentile bootstrap 95\% CIs (seed 20260714, unadjusted). \mbcc{} and GrAInS use the full source training pools (1,219 / 4,414 / 2,646 pairs), whereas BiPO splits the same source pools 90/10 into optimization and internal validation subsets (1,097/122, 3,973/441, and 2,381/265 pairs) without full-pool refitting.}
\label{tab:bipo-grains-matched}
\end{table*}

\begin{table*}[t]
\centering
\small
\setlength{\tabcolsep}{4pt}
\begin{tabular*}{\textwidth}{@{\extracolsep{\fill}}lrrrcc@{}}
\toprule
Metric & BL (\%) & GrAInS-deploy (\%) & \mbcc{} (\%) & GrAInS $-$ BL (pp [95\% CI]) & GrAInS $-$ \mbcc{} (pp [95\% CI]) \\
\midrule
\pass{} & 26.44 & 26.48 & 33.10 & $+0.04$ [$-0.46$, $+0.58$] & $-6.62$ [$-8.15$, $-5.17$] \\
\branchacc{} & 22.52 & 22.56 & 27.72 & $+0.04$ [$-0.23$, $+0.30$] & $-5.16$ [$-6.50$, $-3.87$] \\
MV Accuracy & 22.51 & 22.59 & 27.76 & $+0.08$ [$-0.41$, $+0.58$] & $-5.17$ [$-6.62$, $-3.72$] \\
Fixed Accuracy (seed 11) & 22.55 & 22.59 & 27.89 & $+0.04$ [$-0.46$, $+0.54$] & $-5.30$ [$-6.74$, $-3.85$] \\
BestF1@10 & 37.91 & 38.13 & 45.79 & $+0.23$ [$-0.24$, $+0.68$] & $-7.66$ [$-9.13$, $-6.24$] \\
MV F1 & 33.06 & 33.19 & 39.66 & $+0.13$ [$-0.34$, $+0.61$] & $-6.48$ [$-7.90$, $-5.08$] \\
Fixed F1 (seed 11) & 33.04 & 33.15 & 39.69 & $+0.10$ [$-0.36$, $+0.58$] & $-6.54$ [$-7.95$, $-5.14$] \\
\bottomrule
\end{tabular*}
\caption{Continuous-injection paper-deployment adaptation of GrAInS on Qwen3-8B $\times$ MuSiQue (2,417 dev questions $\times$ 10 seeds). Unlike Table~\ref{tab:bipo-grains-matched}, steering is applied across all 36 layers and all prefill and decoding tokens with hidden-norm restoration, unnormalized PC1 contrast vectors, and strength $\lambda=8$ selected from $\{0,2,4,6,8,10\}$ on the 1,097/122 internal split before full 1,219-pair refitting. Paired differences use unrounded statistics and 5,000 question-bootstrap replicates (seed 20260714, unadjusted).}
\label{tab:grains-paper-deploy}
\end{table*}

Beyond representation-contrast (EAD) and linear-probing (PRS) baselines, we compare \mbcc{} on MuSiQue against adaptations of two recent gradient- or objective-informed steering methods: BiPO~\cite{cao2024personalized} and GrAInS~\cite{nguyen2026grains}.

\paragraph{Local first-order relation to BiPO.}
Consider an unconstrained additive perturbation $a$ at a single prompt-final post-block state with length-normalized answer-token margin $\widetilde{M}_i(a) = S_i^+(h_i^{\mathrm{prompt}}+a) - S_i^-(h_i^{\mathrm{prompt}}+a)$ relative to $\widetilde{M}_i(0)$. For the bidirectional logistic preference loss $\widetilde{\ell}_i^{\mathrm{bi}}(a) = -\mathbb{E}_{d\in\{-1,+1\}}\log\sigma\!\left(d\beta[\widetilde{M}_i(da)-\widetilde{M}_i(0)]\right)$ with inverse temperature $\beta>0$, differentiating at $a=0$ yields $-\nabla_a \widetilde{\ell}_i^{\mathrm{bi}}(0) = \frac{\beta}{2}\nabla_a \widetilde{M}_i(0) = \frac{\beta}{2}g_i$ (since $d^2=1$ for both signs). Thus, the negative gradient of the aligned bidirectional objective at zero perturbation is proportional to the unnormalized local margin gradient $g_i$, whereas \mbcc{} forms the closed-form maximizer of the normalized first-order surrogate via $\hat m \propto \sum_i g_i/\|g_i\|_2$, equalizing per-question directional weight without iterative optimization (this relation concerns an unconstrained perturbation at $a=0$ rather than the normalized trainable vectors below).

\paragraph{Matched-interface adaptations and results.}
Table~\ref{tab:bipo-grains-matched} evaluates BiPO and GrAInS under the same held-out deployment interface as \mbcc{} (2,417 MuSiQue dev questions, ten seeds, shared five-layer windows, single prefill hook with $\eta_l=0.04$, and KV-cache reuse) on the same source training pools. For BiPO, each source pool is partitioned 90/10 into optimization and internal validation subsets (1,097/122, 3,973/441, and 2,381/265 pairs) to optimize five FP32 layer vectors $V=\{v_l\}_{l\in W^*}$ (random unit initialization, seed 20261026; forward-pass unit-normalized as $\hat{v}_l = v_l/\|v_l\|_2$). On each training-pair visit, we sample one sign $d\sim\operatorname{Uniform}\{-1,+1\}$ (seed $20261026+\mathrm{epoch}$) shared across both answer branches and all five selected layers, applying $\tilde{h}_{i,l}^{\mathrm{prompt}} = h_{i,l}^{\mathrm{prompt}} + d\,\eta_l\|h_{i,l}^{\mathrm{prompt}}\|_2\hat{v}_l$ ($\eta_l=0.04$) and minimizing
\[
\mathcal{L}(V) = \frac{1}{N_{\mathrm{opt}}}\sum_{i=1}^{N_{\mathrm{opt}}}\mathbb{E}_d\!\left[-\log\sigma\!\left(d\beta\,[M_i(d,V)-M_i^{\mathrm{ref}}]\right)\right],
\]
where $M_i(d,V)$ is the intervened target--competitor mean answer-token log-probability margin and $M_i^{\mathrm{ref}}$ is its unperturbed value under the same frozen model ($\beta=0.1$). Training runs for 5 epochs using AdamW ($\beta_1=0.9$, $\beta_2=0.999$, $\epsilon=10^{-8}$, weight decay $0.05$, microbatch~1 with gradient accumulation~4 for 1,375 / 4,970 / 2,980 steps, 100-step linear warmup, cosine decay, clip $1.0$), selecting the learning rate from $\{10^{-4}, 5\times 10^{-4}\}$ ($5\times 10^{-4}$ selected on all three models) by end-of-epoch-5 validation loss; internal validation averages the losses for both signs, whereas held-out deployment uses the positive exported directions ($d=+1$). For matched-interface GrAInS on the full training pools, 5-point Gauss--Legendre integrated gradients (zero prompt-embedding baseline, answer embeddings fixed) attribute the mean token-score margin across prompt positions; up to three strictly positive and three strictly negative positions (ties broken by position) are separately zero-masked while preserving position and attention masks to collect positive and negative prompt-final post-block activation shifts, whose centered first principal components (oriented by largest-magnitude loading) form $\operatorname{nrm}(\mathrm{PC1}_{\mathrm{pos}}-\mathrm{PC1}_{\mathrm{neg}})$. Under this matched interface (Table~\ref{tab:bipo-grains-matched}), iterative BiPO achieves higher \pass{} than non-iterative \mbcc{} on Qwen3 ($+1.70$ pp) and Llama ($+1.78$ pp) while \mbcc{} outperforms BiPO on Gemma ($+0.95$ pp; BiPO$-$\mbcc{} $=-0.95$ pp), whereas \mbcc{} outperforms the GrAInS adaptation across all three models by $+2.61$ to $+5.83$ pp (offline compute costs are compared in Appendix~\ref{app:cost}).

\paragraph{Continuous-injection GrAInS adaptation.}
Because GrAInS was originally designed for multi-layer, all-token decoding injection rather than single-token prefill steering, Table~\ref{tab:grains-paper-deploy} additionally evaluates a paper-deployment adaptation on Qwen3-8B $\times$ MuSiQue injecting unnormalized $\mathrm{PC1}_{\mathrm{pos}}-\mathrm{PC1}_{\mathrm{neg}}$ directions with hidden-norm restoration across all 36 layers and all prefill/decode tokens ($\lambda=8$ selected from $\{0,2,4,6,8,10\}$ on the same 1,097/122 split by teacher-forced positive-margin pair count, $49/122$, followed by full-pool refitting). Across all seven accuracy and F1 metrics, GrAInS$-$BL point estimates range from $+0.04$ to $+0.23$ pp, with all seven 95\% CIs spanning zero. GrAInS$-$\mbcc{} point estimates range from $-7.66$ to $-5.16$ pp, with all seven CIs below zero. Thus, the performance gap between \mbcc{} and GrAInS persists under both tested deployment interfaces on Qwen3-8B--MuSiQue.

\section{Internal Answer-Conditioned Geometry and Gradient Alignment}
\label{app:geometry}

\subsection{Pool-Level Geometry and Permutation Tests}
\label{app:pool-geometry}

Tables~\ref{tab:pool-geometry-summary} and~\ref{tab:permutation-null-summary} expand the geometric analysis of \textbf{Q1} (Figure~\ref{fig:figure3} in the main text) across all 21 training pools (12 context-grounded and 9 question-only). For each pool, we evaluate local neighborhood clustering via \(k\)-nearest-neighbor role purity (\(k=10\)) and global separation via cosine distance between target and competitor centroids, comparing early first-token displacements (\(\Delta h\)) against full-answer endpoint residuals (\(r_{\mathrm{end}}\)). To assess statistical significance against finite-sample clustering artifacts, we construct pool-specific permutation nulls by randomly shuffling target/competitor labels 200 times (over up to 512 balanced pairs per role) and comparing each observed statistic against the 95th percentile (\(q_{95}\)) of its null distribution.

\begin{table*}[t]
\centering
\renewcommand{\arraystretch}{0.91}
\footnotesize
\setlength{\tabcolsep}{3pt}
\begin{tabular*}{\textwidth}{@{\extracolsep{\fill}}llcrrrrr@{}}
\toprule
Model & Dataset & Reg. & Pairs & \multicolumn{2}{c}{\(k\)NN purity} & \multicolumn{2}{c}{Centroid dist.} \\
\cmidrule(lr){5-6}\cmidrule(lr){7-8}
 & & & & \(\Delta h\) & \(r_{\mathrm{end}}\) & \(\Delta h\) & \(r_{\mathrm{end}}\) \\
\midrule
Qwen3 & MuSiQue & C & 1,219 & 0.525 & 0.549 & 0.002 & 0.003 \\
Qwen3 & TriviaQA-RC & C & 953 & 0.573 & 0.660 & 0.006 & 0.012 \\
Qwen3 & SQuAD & C & 935 & 0.508 & 0.485 & 0.002 & 0.001 \\
Qwen3 & HotpotQA & C & 939 & 0.516 & 0.525 & 0.002 & 0.002 \\
Qwen3 & TriviaQA-QOnly & Q & 2,163 & 0.556 & 0.593 & 0.004 & 0.009 \\
Qwen3 & NQ-Open & Q & 1,243 & 0.489 & 0.469 & 0.001 & 0.001 \\
Qwen3 & FreebaseQA & Q & 2,342 & 0.907 & 0.838 & 0.073 & 0.044 \\
Llama & MuSiQue & C & 4,414 & 0.517 & 0.525 & 0.003 & 0.004 \\
Llama & TriviaQA-RC & C & 2,630 & 0.536 & 0.641 & 0.005 & 0.017 \\
Llama & SQuAD & C & 3,326 & 0.591 & 0.572 & 0.019 & 0.009 \\
Llama & HotpotQA & C & 3,386 & 0.543 & 0.562 & 0.004 & 0.004 \\
Llama & TriviaQA-QOnly & Q & 3,532 & 0.521 & 0.600 & 0.004 & 0.012 \\
Llama & NQ-Open & Q & 2,832 & 0.503 & 0.494 & 0.002 & 0.002 \\
Llama & FreebaseQA & Q & 5,793 & 0.940 & 0.844 & 0.120 & 0.062 \\
Gemma & MuSiQue & C & 2,646 & 0.520 & 0.797 & 0.011 & 0.122 \\
Gemma & TriviaQA-RC & C & 1,390 & 0.589 & 0.815 & 0.025 & 0.126 \\
Gemma & SQuAD & C & 1,777 & 0.487 & 0.758 & 0.006 & 0.083 \\
Gemma & HotpotQA & C & 1,951 & 0.648 & 0.868 & 0.050 & 0.167 \\
Gemma & TriviaQA-QOnly & Q & 2,308 & 0.508 & 0.819 & 0.012 & 0.154 \\
Gemma & NQ-Open & Q & 1,911 & 0.484 & 0.826 & 0.003 & 0.136 \\
Gemma & FreebaseQA & Q & 2,330 & 0.814 & 0.903 & 0.098 & 0.168 \\
\midrule
Unweighted mean & All pools & -- & 21 pools & 0.585 & 0.674 & 0.022 & 0.054 \\
\bottomrule
\end{tabular*}
\caption{Pool-level pre-intervention answer-branch geometry. Regime C denotes context-grounded benchmarks and Q denotes question-only boundary benchmarks. Each pair contributes one target and one generated competitor representation.}
\label{tab:pool-geometry-summary}
\end{table*}

\begin{table*}[t]
\centering
\small
\setlength{\tabcolsep}{4pt}
\begin{tabular*}{\textwidth}{@{\extracolsep{\fill}}llrrrr@{}}
\toprule
Diagnostic & Representation & Mean observed & 95\% CI across pools & Pools above null \(q_{95}\) & Context / Q-only \\
\midrule
\(k\)-NN purity & \(\Delta h\) & 0.585 & [0.534, 0.646] & 15/21 & 10/12; 5/9 \\
\(k\)-NN purity & \(r_{\mathrm{end}}\) & 0.674 & [0.613, 0.735] & 18/21 & 11/12; 7/9 \\
Centroid distance & \(\Delta h\) & 0.022 & [0.009, 0.037] & 19/21 & 12/12; 7/9 \\
Centroid distance & \(r_{\mathrm{end}}\) & 0.054 & [0.029, 0.082] & 19/21 & 12/12; 7/9 \\
\bottomrule
\end{tabular*}
\caption{Aggregate geometry and pool-specific permutation-threshold exceedances. Means and intervals are unweighted over the 21 model--dataset training pools. The right columns count pools whose observed statistic exceeds that pool's empirical 95th-percentile permutation threshold.}
\label{tab:permutation-null-summary}
\end{table*}

Across the 21 pools, unweighted mean \(k\)-NN purity increases from 0.585 in \(\Delta h\) (exceeding \(q_{95}\) in 15/21 pools) to 0.674 in \(r_{\mathrm{end}}\) (18/21 pools), while centroid cosine distance more than doubles from 0.022 to 0.054 (19/21 pools above \(q_{95}\)). Notably, strong endpoint separation also appears in several question-only pools (such as FreebaseQA), reinforcing our main conclusion that representational separability is a widespread signature of distinct output branches rather than a sufficient condition for pre-generation controllability.

\subsection{Layerwise Emergence and Figure 1 Visualization Details}
\label{app:layerwise-emergence}

Table~\ref{tab:layerwise-dsi-audit} compares each individual context-grounded benchmark's peak DSI layer against the model-shared five-layer window selected by Eq.~(14). While individual dataset peaks vary across depth---for instance, Gemma's raw \(r_{\mathrm{end}}\) DSI peaks at the initial decoder layer (layer~0) on three benchmarks, whereas \(\Delta h\) peaks in middle-to-late layers---requiring both \(\widetilde{\mathrm{DSI}}_{\Delta h}\) and \(\widetilde{\mathrm{DSI}}_{r_{\mathrm{end}}}\) to be jointly high selects middle-to-late windows that retain a dataset-averaged 88.3\%--94.1\% of peak directional stability.

\begin{table*}[t]
\centering
\small
\setlength{\tabcolsep}{4pt}
\begin{tabular*}{\textwidth}{@{\extracolsep{\fill}}llrrrrr@{}}
\toprule
Model & Rep. & Selected layers & Dataset peak layers & Mean window DSI & Mean frac. of peak & Contains peak \\
\midrule
Qwen3 & \(\Delta h\) & 17--21 & 15,19,15,21 & 0.091 & 0.917 & 2/4 \\
Qwen3 & \(r_{\mathrm{end}}\) & 17--21 & 18,21,14,35 & 0.138 & 0.933 & 2/4 \\
Llama & \(\Delta h\) & 8--12 & 9,7,7,11 & 0.128 & 0.941 & 2/4 \\
Llama & \(r_{\mathrm{end}}\) & 8--12 & 12,11,17,11 & 0.164 & 0.922 & 3/4 \\
Gemma & \(\Delta h\) & 26--30 & 10,26,41,25 & 0.158 & 0.883 & 1/4 \\
Gemma & \(r_{\mathrm{end}}\) & 26--30 & 35,0,0,0 & 0.561 & 0.883 & 0/4 \\
\bottomrule
\end{tabular*}
\caption{Layerwise DSI summary for the four context-grounded training benchmarks. Dataset peak layers (0-indexed, where 0 denotes the initial decoder layer) are ordered as HotpotQA, MuSiQue, SQuAD, and TriviaQA-RC. The final column counts how often a dataset-specific peak lies inside the selected model-shared window.}
\label{tab:layerwise-dsi-audit}
\end{table*}

\paragraph{Visualization protocol for Figure~\ref{fig:mbcc_overview}.}
In Figure~\ref{fig:mbcc_overview} of the main text, Panel~B projects 900 target and 900 competitor training-pool endpoint residuals (\(r_{\mathrm{end}}\)) from Qwen3-8B on MuSiQue (layer~19, the center of its selected window) onto the global mean branch-contrast axis and the first orthogonal principal component. Panel~C illustrates token-by-token hidden-state trajectories on a held-out MuSiQue question sampled 50 times (seeds \(11, 22, \ldots, 550\) under the standard decoding parameters), where baseline sampling produces 13 target hits, 29 dominant-competitor hits, and 8 other errors (causing majority voting to fail), whereas prefill-only \mbcc{} steers all 50 trajectories to valid target aliases. Both two-dimensional projections are constructed strictly for visual illustration and play no role in direction estimation or intervention.

\subsection{Local and Cross-Fitted Gradient Alignment}
\label{app:alignment}

To bridge geometric separation (\textbf{Q1}) and functional steering (\textbf{Q3}), we examine how representation differences relate to likelihood-margin gradients \(g_{i,l}^{\mathrm{loc}} = \nabla_h M_{i,l}(h)|_{h=h^{\mathrm{prompt}}_{i,l}}\). Table~\ref{tab:sample-local-alignment} measures within-example cosine similarity (\(\times 10^3\)) between \(g_{i,l}^{\mathrm{loc}}\) and each question's own early displacement (\(\Delta h\)) or endpoint contrast (\(r_{\mathrm{end}}\)), averaged over the selected five-layer window. Local alignment with endpoint geometry is positive in 20 of 21 pools (reaching \(48.4\times 10^{-3}\) on Gemma--MuSiQue) and numerically larger for \(r_{\mathrm{end}}\) than \(\Delta h\) in 16 of the 21 pools (with Gemma's four context-grounded pools and FreebaseQA having higher early \(\Delta h\) alignment), whereas \(\Delta h\) alignment is near zero or slightly negative in several Qwen3 and Llama pools---helping explain why raw representation contrasts (EAD) remain noisy surrogates for the functional gradient.

\begin{table*}[t]
\centering
\renewcommand{\arraystretch}{0.91}
\footnotesize
\setlength{\tabcolsep}{2pt}
\begin{tabular*}{\textwidth}{@{\extracolsep{\fill}}llcrrrrr@{}}
\toprule
Model & Dataset & Reg. & \(n_{\Delta}/n_r\) & \multicolumn{2}{c}{\(\Delta h\) local cosine \(\times 10^3\)} & \multicolumn{2}{c}{\(r_{\mathrm{end}}\) local cosine \(\times 10^3\)} \\
\cmidrule(lr){5-6}\cmidrule(lr){7-8}
 & & & & Mean [95\% CI] & Positive frac. & Mean [95\% CI] & Positive frac. \\
\midrule
Qwen3 & MuSiQue & C & 952/1,219 & 3.0 [2.1,3.8] & 0.61 & 6.3 [5.5,7.1] & 0.68 \\
Qwen3 & TriviaQA-RC & C & 860/953 & 0.2 [$-$0.8,1.2] & 0.49 & 6.9 [5.9,7.8] & 0.66 \\
Qwen3 & SQuAD & C & 631/935 & $-$1.3 [$-$2.5,$-$0.2] & 0.47 & 3.1 [1.9,4.4] & 0.54 \\
Qwen3 & HotpotQA & C & 729/939 & 1.0 [0.0,2.0] & 0.54 & 4.3 [3.3,5.3] & 0.60 \\
Qwen3 & TriviaQA-QOnly & Q & 1,985/2,163 & $-$0.8 [$-$1.4,$-$0.1] & 0.49 & 5.1 [4.4,5.7] & 0.64 \\
Qwen3 & NQ-Open & Q & 910/1,243 & 0.4 [$-$0.6,1.4] & 0.51 & 5.8 [4.8,6.7] & 0.61 \\
Qwen3 & FreebaseQA & Q & 2,325/2,342 & $-$1.7 [$-$2.4,$-$1.1] & 0.47 & 4.7 [4.1,5.3] & 0.63 \\
Llama & MuSiQue & C & 3,481/4,414 & $-$2.5 [$-$3.1,$-$1.8] & 0.45 & 1.9 [1.4,2.4] & 0.54 \\
Llama & TriviaQA-RC & C & 2,162/2,630 & $-$0.5 [$-$1.4,0.4] & 0.48 & 3.5 [2.8,4.2] & 0.58 \\
Llama & SQuAD & C & 2,210/3,326 & 12.2 [11.1,13.3] & 0.69 & 12.6 [11.7,13.4] & 0.67 \\
Llama & HotpotQA & C & 2,523/3,386 & 0.8 [$-$0.0,1.6] & 0.51 & 2.5 [1.8,3.1] & 0.54 \\
Llama & TriviaQA-QOnly & Q & 3,113/3,532 & $-$1.7 [$-$2.5,$-$1.0] & 0.47 & 1.1 [0.5,1.7] & 0.53 \\
Llama & NQ-Open & Q & 2,247/2,832 & 2.7 [1.7,3.7] & 0.53 & 4.1 [3.4,4.9] & 0.56 \\
Llama & FreebaseQA & Q & 5,778/5,793 & 15.0 [14.1,15.8] & 0.66 & 25.9 [25.1,26.7] & 0.80 \\
Gemma & MuSiQue & C & 1,927/2,646 & 56.0 [53.6,58.6] & 0.86 & 48.4 [46.0,50.7] & 0.80 \\
Gemma & TriviaQA-RC & C & 1,202/1,390 & 30.6 [28.2,32.9] & 0.80 & 29.0 [26.9,31.0] & 0.79 \\
Gemma & SQuAD & C & 1,042/1,777 & 1.1 [$-$2.9,5.1] & 0.56 & $-$1.0 [$-$3.3,1.3] & 0.53 \\
Gemma & HotpotQA & C & 1,489/1,951 & 42.6 [40.2,44.9] & 0.88 & 25.9 [23.9,28.0] & 0.80 \\
Gemma & TriviaQA-QOnly & Q & 2,114/2,308 & 19.9 [18.6,21.2] & 0.76 & 20.2 [19.0,21.4] & 0.76 \\
Gemma & NQ-Open & Q & 1,649/1,911 & 19.1 [17.5,20.8] & 0.73 & 22.4 [21.0,23.9] & 0.76 \\
Gemma & FreebaseQA & Q & 2,327/2,330 & 49.6 [47.9,51.4] & 0.91 & 43.3 [41.9,44.6] & 0.92 \\
\bottomrule
\end{tabular*}
\caption{Sample-local geometry--gradient alignment across 21 training pools. Regime C denotes context-grounded benchmarks and Q denotes question-only boundary benchmarks. \(n_{\Delta}/n_r\) reports eligible pair counts for \(\Delta h\) and endpoint representations.}
\label{tab:sample-local-alignment}
\end{table*}

In contrast, Table~\ref{tab:crossfit-alignment} evaluates whether local gradients share a transferable task-level component across different questions via five-fold question-grouped cross-fitting: in every fold, the normalized mean gradient direction estimated on four training folds is compared against held-out sample-local gradients in the fifth fold. Remarkably, the cross-fitted mean-to-local gradient cosine is strictly positive with 95\% confidence intervals above zero in \emph{all 21 training pools} (ranging from 0.098 to 0.322 across context-grounded settings, and 0.140, 0.135, 0.108 on MuSiQue for Qwen3, Llama, and Gemma). These modest but highly consistent positive cosines indicate that while individual questions exhibit substantial instance-specific gradient variation, averaging unit gradients isolates a genuine shared correction component across questions.

\begin{table*}[t]
\centering
\renewcommand{\arraystretch}{0.91}
\footnotesize
\setlength{\tabcolsep}{3pt}
\begin{tabular*}{\textwidth}{@{\extracolsep{\fill}}llcrrrr@{}}
\toprule
Model & Dataset & Reg. & \(n\) & Mean-to-local gradient & Mean-to-\(\Delta h\) \(\times 10^3\) & Mean-to-\(r_{\mathrm{end}}\) \(\times 10^3\) \\
\midrule
Qwen3 & MuSiQue & C & 1,219 & 0.140 [0.127,0.153] & 1.1 & 2.3 \\
Qwen3 & TriviaQA-RC & C & 953 & 0.215 [0.200,0.230] & 4.2 & 11.3 \\
Qwen3 & SQuAD & C & 935 & 0.111 [0.098,0.124] & 0.9 & 5.1 \\
Qwen3 & HotpotQA & C & 939 & 0.098 [0.088,0.108] & 0.4 & 1.1 \\
Qwen3 & TriviaQA-QOnly & Q & 2,163 & 0.148 [0.139,0.157] & 1.3 & 5.7 \\
Qwen3 & NQ-Open & Q & 1,243 & 0.052 [0.043,0.061] & $-$0.1 & $-$0.7 \\
Qwen3 & FreebaseQA & Q & 2,342 & 0.252 [0.247,0.258] & 4.1 & 12.3 \\
Llama & MuSiQue & C & 4,414 & 0.135 [0.128,0.141] & $-$0.5 & $-$2.2 \\
Llama & TriviaQA-RC & C & 2,630 & 0.184 [0.177,0.191] & 3.0 & 6.4 \\
Llama & SQuAD & C & 3,326 & 0.322 [0.311,0.334] & 26.2 & 18.8 \\
Llama & HotpotQA & C & 3,386 & 0.141 [0.134,0.148] & 5.6 & 6.3 \\
Llama & TriviaQA-QOnly & Q & 3,532 & 0.164 [0.159,0.169] & 0.5 & $-$0.1 \\
Llama & NQ-Open & Q & 2,832 & 0.083 [0.075,0.090] & 7.8 & 3.6 \\
Llama & FreebaseQA & Q & 5,793 & 0.493 [0.487,0.498] & 31.3 & 49.3 \\
Gemma & MuSiQue & C & 2,646 & 0.108 [0.102,0.114] & 6.3 & 21.4 \\
Gemma & TriviaQA-RC & C & 1,390 & 0.219 [0.209,0.230] & 14.9 & 22.2 \\
Gemma & SQuAD & C & 1,777 & 0.138 [0.127,0.148] & 4.4 & 41.5 \\
Gemma & HotpotQA & C & 1,951 & 0.282 [0.266,0.298] & 15.3 & 10.1 \\
Gemma & TriviaQA-QOnly & Q & 2,308 & 0.116 [0.111,0.121] & 4.5 & 3.9 \\
Gemma & NQ-Open & Q & 1,911 & 0.069 [0.061,0.076] & $-$0.8 & 17.2 \\
Gemma & FreebaseQA & Q & 2,330 & 0.363 [0.359,0.368] & 106.4 & 98.7 \\
\bottomrule
\end{tabular*}
\caption{Cross-fitted shared-gradient alignment. The main cosine column compares a train-fold mean correction direction against held-out sample-local gradients. Geometry columns show the same cross-fitted mean direction projected onto the two train-pool geometry families.}
\label{tab:crossfit-alignment}
\end{table*}

\subsection{Permutation Controls and Held-Out Subgroup Alignment}
\label{app:null-shortcut}

Table~\ref{tab:alignment-null-audit} summarizes permutation and shortcut-control checks across the 42 pool-by-representation cells (21 pools \(\times \{ \Delta h, r_{\mathrm{end}} \}\)). Observed local geometry--gradient alignment exceeds 199-replicate pair-label permutations in 30/42 cells and independent target/competitor role-flip permutations in 32/42 cells. Furthermore, on an eight-cell confirmatory subset stratified by identical first answer token or matched answer frequency (999 grouped permutations each), alignment remains above the grouped null in 6/8 and 5/8 cells, respectively, weighing against simple first-token or answer-frequency shortcut explanations in the tested subsets.

\begin{table*}[t]
\centering
\small
\setlength{\tabcolsep}{4pt}
\begin{tabular}{p{0.24\textwidth}p{0.12\textwidth}p{0.13\textwidth}p{0.13\textwidth}p{0.28\textwidth}}
\toprule
Diagnostic & Rows & Supported & Power / scope & Interpretation \\
\midrule
Sample-local bootstrap & 42 & 31/42 & 21 pools \(\times\) 2 geometry families & Geometry is locally aligned more often for endpoint than entry displacement. \\
Pair-label permutation & 42 & 30/42 & 199 random + observed & Effects usually exceed pair-randomized geometry. \\
Independent role flip & 42 & 32/42 & 199 random + observed & Orientation is usually target-consistent. \\
Cross-fitted mean-to-local gradient & 21 pools & 21/21 positive & grouped folds & Positive shared component in every pool; magnitudes remain modest. \\
Cross-fitted mean-to-geometry & 42 & 35/42 & grouped folds & Shared-gradient direction often but not always aligns with geometry. \\
Dev functional alignment & 21 pools & 21/21 positive & diagnostic only & Direction is detectable in teacher-forced dev gradients. \\
First-token grouped null & 8 & 6/8 & 6 adequate, 2 limited & Confirmatory subset reduces simple first-token shortcut explanations. \\
Answer-frequency grouped null & 8 & 5/8 & 8 adequate & Confirmatory subset reduces answer-frequency shortcut explanations. \\
\bottomrule
\end{tabular}
\caption{Permutation-null and shortcut-control summary for geometry--gradient alignment. Shared-gradient and dev functional-alignment rows are counted over 21 model--dataset pools; geometry rows retain the 42 cells arising from two geometry families per pool. Supported counts indicate cells exceeding their individual bootstrap or permutation thresholds without familywise multiplicity adjustment.}
\label{tab:alignment-null-audit}
\end{table*}

Evaluating the train-derived \mbcc{} direction on held-out development questions under teacher forcing confirms that mean gradient alignment remains positive in 21/21 pools (cross-pool mean cosine \(0.189\)). Comparing held-out outcome subgroups shows expected directional associations---questions rescued from \(k=0\) exhibit higher gradient alignment than unchanged-incorrect questions in 14/21 pools (8/21 CIs \(>0\), mean cosine difference \(0.080\)), and protected correct questions exceed damaged questions in 20/21 pools (11/21 CIs \(>0\), mean cosine difference \(0.111\))---though subgroup variance precludes using static alignment alone as an instance-level router.

\section{Ablations, Sensitivity Analyses, and Behavioral Anatomy}
\label{app:focused-controls}

\subsection{Objective-Component and Alternative-Competitor Ablations}
\label{app:component-ablation}

Tables~\ref{tab:component-ablation}--\ref{tab:alternative-competitor} dissect how the two halves of the contrastive likelihood margin and the choice of negative branch contribute to \mbcc{} on MuSiQue. In Table~\ref{tab:component-ablation}, both target promotion (\(\nabla_h S^+\)) and competitor suppression (\(-\nabla_h S^-\)) yield substantial standalone gains over baseline across all three architectures, confirming that recurrent wrong answers carry actionable negative supervision rather than pure noise. Their relative leverage is architecture-dependent: competitor suppression alone matches full \mbcc{} on Qwen3 (\(+6.99\) vs.\ \(+6.66\) pp), target promotion captures most of the improvement on Gemma (\(+2.61\) vs.\ \(+2.94\) pp), and combining both yields the largest combined gain on Llama (\(+3.64\) pp vs.\ \(+1.94\) and \(+2.36\) pp, where Table~\ref{tab:component-bestf1-cosines} reveals near-orthogonal target and competitor directions with cosine \(0.005\)). Full \mbcc{} captures near-best or best performance across all three models without requiring model-specific arm selection.

\begin{table}[tb]
\centering
\footnotesize
\renewcommand{\arraystretch}{0.94}
\setlength{\tabcolsep}{1.8pt}
\textit{Panel A: absolute \pass{} scores and gains over baseline.}\par\smallskip
\begin{tabular*}{\columnwidth}{@{\extracolsep{\fill}}lrrrr@{}}
\toprule
Model & BL & Target & Competitor & \mbcc{} \\
\midrule
Qwen3 & 26.44 & 32.19 (+5.75) & 33.43 (+6.99) & 33.10 (+6.66) \\
Llama & 39.55 & 41.49 (+1.94) & 41.91 (+2.36) & 43.19 (+3.64) \\
Gemma & 42.66 & 45.27 (+2.61) & 44.23 (+1.57) & 45.59 (+2.94) \\
\bottomrule
\end{tabular*}
\par\smallskip
\textit{Panel B: paired direct comparisons in percentage points.}\par\smallskip
\begin{tabular*}{\columnwidth}{@{\extracolsep{\fill}}llr@{}}
\toprule
Model & Comparison & \(\Delta\pass{}\) [95\% CI] \\
\midrule
Qwen3 & \mbcc{}--Target & +0.91 [+0.17,+1.65] \\
Qwen3 & \mbcc{}--Competitor & $-$0.33 [$-$1.20,+0.50] \\
Qwen3 & Target--Competitor & $-$1.24 [$-$2.28,$-$0.21] \\
Llama & \mbcc{}--Target & +1.70 [+0.95,+2.48] \\
Llama & \mbcc{}--Competitor & +1.28 [$-$0.12,+2.69] \\
Llama & Target--Competitor & $-$0.41 [$-$1.94,+1.08] \\
Gemma & \mbcc{}--Target & +0.33 [$-$0.29,+0.95] \\
Gemma & \mbcc{}--Competitor & +1.37 [+0.66,+2.11] \\
Gemma & Target--Competitor & +1.03 [+0.25,+1.82] \\
\bottomrule
\end{tabular*}
\caption{Objective-component ablations on MuSiQue. Panel A gives absolute \pass{} percentages, with gains over baseline in parentheses. Panel B gives paired direct-comparison \(\Delta\pass{}\) percentage points with 95\% bootstrap intervals.}
\label{tab:component-ablation}
\end{table}

\begin{table}[tb]
\centering
\footnotesize
\renewcommand{\arraystretch}{0.94}
\setlength{\tabcolsep}{2pt}
\begin{tabular*}{\columnwidth}{@{\extracolsep{\fill}}llr@{}}
\toprule
Model & Check & Value \\
\midrule
Qwen3 & BestF1 \mbcc{}--Target & +0.09 [$-$0.52,+0.71] \\
Qwen3 & BestF1 \mbcc{}--Competitor & +0.77 [+0.01,+1.52] \\
Qwen3 & Direction cosines & 0.975 / 0.938 / 0.858 \\
Llama & BestF1 \mbcc{}--Target & +1.04 [+0.40,+1.69] \\
Llama & BestF1 \mbcc{}--Competitor & +3.99 [+2.89,+5.10] \\
Llama & Direction cosines & 0.934 / 0.343 / 0.005 \\
Gemma & BestF1 \mbcc{}--Target & +0.38 [$-$0.14,+0.93] \\
Gemma & BestF1 \mbcc{}--Competitor & +1.31 [+0.69,+1.95] \\
Gemma & Direction cosines & 0.825 / 0.713 / 0.226 \\
\bottomrule
\end{tabular*}
\caption{Auxiliary component checks. BestF1 rows give paired percentage-point differences. Direction cosines are reported as \(\cos(\mbcc{},\mathrm{target})\) / \(\cos(\mbcc{},\mathrm{competitor})\) / \(\cos(\mathrm{target},\mathrm{competitor})\), averaged over the selected layers.}
\label{tab:component-bestf1-cosines}
\end{table}

\begin{table}[tb]
\centering
\footnotesize
\renewcommand{\arraystretch}{0.94}
\setlength{\tabcolsep}{2pt}
\textit{Panel A: absolute \pass{} scores.}\par\smallskip
\begin{tabular*}{\columnwidth}{@{\extracolsep{\fill}}lrrr@{}}
\toprule
Model & BL & Rec. common & Matched alt. \\
\midrule
Qwen3 & 26.44 & 32.97 (+6.54) & 33.80 (+7.36) \\
Llama & 39.55 & 44.60 (+5.05) & 44.02 (+4.47) \\
Gemma & 42.66 & 45.14 (+2.48) & 44.56 (+1.90) \\
\bottomrule
\end{tabular*}
\par\smallskip
\textit{Panel B: direct comparison.}\par\smallskip
\begin{tabular*}{\columnwidth}{@{\extracolsep{\fill}}lrr@{}}
\toprule
Model & Rec.--Alt. & Wins Rec./Alt./Tie \\
\midrule
Qwen3 & $-$0.83 [$-$1.78,+0.17] & 61/81/2275 \\
Llama & +0.58 [$-$0.21,+1.37] & 53/39/2325 \\
Gemma & +0.58 [+0.04,+1.12] & 29/15/2373 \\
\bottomrule
\end{tabular*}
\caption{Alternative competitor selection on MuSiQue. Absolute columns are \pass{} percentages, with gain over baseline in parentheses. The recurrent-common arm is re-estimated on the shared subset of training questions admitting at least two distinct wrong branches. The direct difference is recurrent-common minus matched-alternative \(\Delta\pass{}\) in percentage points.}
\label{tab:alternative-competitor}
\end{table}

To test sensitivity to the specific negative candidate, Table~\ref{tab:alternative-competitor} restricts MuSiQue training pools to questions containing at least two distinct incorrect answer branches (320 Qwen3, 2,429 Llama, and 1,029 Gemma training questions) and compares directions built from the dominant recurrent competitor against directions built from a secondary generated wrong answer matched deterministically by closest answer-token length and baseline teacher-forced mean per-token NLL. Both negative constructions yield clear held-out gains over baseline; the recurrent-minus-alternative difference is \(+0.58\) pp on Gemma (95\% CI \([+0.04, +1.12]\)), \(+0.58\) pp on Llama (\([-0.21, +1.37]\)), and \(-0.83\) pp on Qwen3 (\([-1.78, +0.17]\)), indicating that \mbcc{} remains effective across reasonable within-question negative choices rather than requiring a uniquely privileged competitor.

\subsection{Direction Specificity, Window, Dose, and Operator Sensitivity}
\label{app:direction-specificity}

\begin{table*}[t]
\centering
\small
\setlength{\tabcolsep}{3pt}
\begin{tabular*}{\textwidth}{@{\extracolsep{\fill}}p{0.21\textwidth}rrrrp{0.11\textwidth}r@{}}
\toprule
Arm & \pass{} & \(\Delta\pass{}\) & \(\Delta\branchacc\) & \(\Delta\)BestF1 & S/D/N & Changed \\
\midrule
Intended \mbcc{} & 33.10 & +6.66 [+5.09, +8.19] & +5.20 & +7.88 & 266/105/+161 & 65.2 \\
Random direction mean (5 arms) & 26.02 & $-$0.41 (sd 0.24) & $-$0.23 & $-$0.37 & 9.0/19.0/$-$10.0 & 21.7 \\
Sign reversal & 3.31 & $-$23.13 [$-$24.87, $-$21.43] & $-$19.62 & $-$26.92 & 14/573/$-$559 & 87.8 \\
Role/sign shuffle & 27.39 & +0.95 [$-$0.25, +2.19] & +0.64 & +2.84 & 125/102/+23 & 55.6 \\
Early-window control & 31.98 & +5.54 [+4.22, +6.83] & +5.11 & +7.09 & 201/67/+134 & 53.2 \\
\bottomrule
\end{tabular*}
\caption{Representative Qwen3--MuSiQue direction-specificity controls. \(\Delta\) columns are percentage points. Changed is the percentage of paired questions whose ten cleaned output strings differ as a list between baseline and the control arm; the denominator is \(n\) question groups. For the random row, \pass{}, \(\Delta\branchacc{}\), \(\Delta\)BestF1, S/D/N, and Changed are means over the five random arms; S/D/N are mean question counts, and the across-arm standard deviation is shown for \(\Delta\pass{}\).}
\label{tab:representative-null-controls}
\end{table*}

\begin{table*}[t]
\centering
\begin{minipage}[t]{0.455\textwidth}
\vspace{0pt}
\centering
\footnotesize
\setlength{\tabcolsep}{3pt}
\begin{tabular*}{\linewidth}{@{\extracolsep{\fill}}lrrrrrr@{}}
\toprule
Model & 0.10 & 0.20 & 0.30 & 0.40 & 0.50 & 1.00 \\
\midrule
Qwen3 & +6.29 & +6.66 & +5.38 & +4.30 & +3.10 & $-$5.38 \\
Llama & +2.77 & +3.64 & +1.78 & +0.66 & +0.12 & $-$1.20 \\
Gemma & +1.12 & +2.94 & +3.76 & +5.21 & +5.79 & +6.58 \\
\bottomrule
\end{tabular*}
\captionof{table}{MuSiQue dose sweep. Entries report \(\Delta\pass{}\) (pp) across total relative budgets \(\eta_{\mathrm{tot}}\); \(0.20\) is the fixed main-paper budget.}
\label{tab:dose-sweep}
\end{minipage}\hfill
\begin{minipage}[t]{0.515\textwidth}
\vspace{0pt}
\centering
\footnotesize
\setlength{\tabcolsep}{1.5pt}
\begin{tabular*}{\linewidth}{@{\extracolsep{\fill}}lrrrr@{}}
\toprule
Operator & \pass{} & \(\Delta\pass{}\) & \(\Delta\)BestF1@10 & S/D/N \\
\midrule
Relative additive & 33.10 & +6.66 & +7.88 & 266/105/+161 \\
Matched rotation & 32.73 & +6.29 & +7.47 & 259/107/+152 \\
\bottomrule
\end{tabular*}
\captionof{table}{Additive versus norm-preserving matched-rotation updates on Qwen3--MuSiQue (2,417 questions; \pass{}-label agreement 99.46\%, exact-\(k\) agreement 96.98\%, mean \(|\Delta k|=0.047\)).}
\label{tab:operator-audit}
\end{minipage}
\end{table*}

\begin{table*}[t]
\centering
\small
\renewcommand{\arraystretch}{0.92}
\setlength{\tabcolsep}{2.5pt}
\begin{tabular*}{\textwidth}{@{\extracolsep{\fill}}p{0.08\textwidth}p{0.12\textwidth}p{0.09\textwidth}rrrrrp{0.11\textwidth}@{}}
\toprule
Model & Dataset & Dataset window & BL & Shared & Dataset & Dataset--BL & Dataset--Shared & S/D/N \\
\midrule
Qwen3 & MuSiQue & 17--21 & 26.44 & 33.10 & 33.10 & +6.66 & +0.00 & 266/105/+161 \\
Qwen3 & TriviaQA-RC & 19--23 & 73.25 & 75.60 & 76.35 & +3.10 & +0.75 & 87/25/+62 \\
Qwen3 & SQuAD & 13--17 & 82.50 & 87.55 & 86.05 & +3.55 & $-$1.50 & 107/36/+71 \\
Qwen3 & HotpotQA & 14--18 & 55.90 & 58.15 & 55.55 & $-$0.35 & $-$2.60 & 78/85/$-$7 \\
Llama & MuSiQue & 9--13 & 39.55 & 43.19 & 42.61 & +3.06 & $-$0.58 & 176/102/+74 \\
Llama & TriviaQA-RC & 10--14 & 81.20 & 83.45 & 84.40 & +3.20 & +0.95 & 70/6/+64 \\
Llama & SQuAD & 6--10 & 88.55 & 90.50 & 90.10 & +1.55 & $-$0.40 & 49/18/+31 \\
Llama & HotpotQA & 6--10 & 62.00 & 66.05 & 65.40 & +3.40 & $-$0.65 & 95/27/+68 \\
Gemma & MuSiQue & 26--30 & 42.66 & 45.59 & 45.59 & +2.94 & +0.00 & 99/28/+71 \\
Gemma & TriviaQA-RC & 23--27 & 81.80 & 82.25 & 82.55 & +0.75 & +0.30 & 24/9/+15 \\
Gemma & SQuAD & 26--30 & 89.00 & 89.65 & 89.65 & +0.65 & +0.00 & 26/13/+13 \\
Gemma & HotpotQA & 26--30 & 62.35 & 63.70 & 63.70 & +1.35 & +0.00 & 36/9/+27 \\
\bottomrule
\end{tabular*}
\caption{Comparison between the model-shared five-layer window and dataset-specific dual-high windows across the 12 context-grounded settings (\pass{} in \%; differences in pp).}
\label{tab:dataset-window-audit}
\end{table*}

\begin{table*}[t]
\centering
\footnotesize
\setlength{\tabcolsep}{2pt}
\begin{tabular*}{\textwidth}{@{\extracolsep{\fill}}lcccccc@{}}
\toprule
& \multicolumn{2}{c}{Width $k=3$ ($\eta_l \approx 0.0667$)} & \multicolumn{2}{c}{Width $k=5$ ($\eta_l = 0.0400$)} & \multicolumn{2}{c}{Width $k=7$ ($\eta_l \approx 0.0286$)} \\
\cmidrule(lr){2-3}\cmidrule(lr){4-5}\cmidrule(l){6-7}
Model & Win. & \pass{} / $\Delta$ [95\% CI] & Win. & \pass{} / $\Delta$ [95\% CI] & Win. & \pass{} / $\Delta$ [95\% CI] \\
\midrule
Qwen3-8B & 17--19 & 32.77 / $+6.33$ [$+4.84$, $+7.90$] & 17--21 & 33.10 / $+6.66$ [$+5.13$, $+8.23$] & 15--21 & 33.22 / $+6.79$ [$+5.25$, $+8.36$] \\
Llama-3.1-8B & 10--12 & 43.32 / $+3.76$ [$+2.44$, $+5.09$] & 8--12 & 43.19 / $+3.64$ [$+2.36$, $+4.92$] & 7--13 & 43.24 / $+3.68$ [$+2.40$, $+5.01$] \\
Gemma-2-9B-it & 27--29 & 45.18 / $+2.52$ [$+1.65$, $+3.43$] & 26--30 & 45.59 / $+2.94$ [$+2.03$, $+3.85$] & 26--32 & 44.81 / $+2.15$ [$+1.32$, $+3.02$] \\
\bottomrule
\end{tabular*}
\caption{Window-width sensitivity on MuSiQue under the train-only dual-high DSI selection rule at fixed total layer-coefficient budget $\eta_{\mathrm{tot}}=0.20$ ($\eta_l = 0.20/k$; 0-based layer indices; full MuSiQue training pools of 1,219 / 4,414 / 2,646 pairs). Entries report held-out \pass{} (\%) and paired $\Delta$\pass{} gains over baseline (pp) with 5,000-replicate question-bootstrap 95\% CIs (seed 20260714).}
\label{tab:window-width-sweep}
\end{table*}

We next verify directional specificity and hyperparameter robustness:
\begin{itemize}
\setlength{\itemsep}{2pt}
\item \textbf{Random, sign-reversed, and early-layer controls (Table~\ref{tab:representative-null-controls}):} On Qwen3--MuSiQue, five independent unit-normalized Gaussian directions leave \pass{} virtually unchanged (\(-0.41\) pp mean, SD \(0.24\)), and randomly flipping target/competitor signs per training pair reduces the effect to \(+0.95\) pp (\([-0.25, +2.19]\)). Conversely, negating the learned \mbcc{} vector collapses \pass{} by \(-23.13\) pp (from 26.44\% down to 3.31\%), showing strong sensitivity to intervention orientation. Applying the layerwise \mbcc{} directions constructed for an earlier five-layer window (layers 8--12 instead of 17--21) still recovers \(+5.54\) pp, showing that usable correction signals span a broad mid-to-late depth range rather than a single brittle layer.
\item \textbf{Intervention dose sweep (Table~\ref{tab:dose-sweep}):} With \(\eta_{\mathrm{tot}}=0.20\) (\(\eta_l=0.04\)) fixed for the main evaluation, sweeping \(\eta_{\mathrm{tot}} \in [0.10, 1.00]\) on MuSiQue evaluates dose sensitivity: all three models maintain positive gains across \(0.10\text{--}0.50\), with Qwen3 and Llama peaking near \(0.20\) before over-steering degrades output at \(1.00\), whereas Gemma continues improving up to \(1.00\) (\(+6.58\) pp).
\item \textbf{Additive versus norm-preserving rotation update (Table~\ref{tab:operator-audit}):} Replacing the relative-additive shift (Eq.~\eqref{eq:mbcc_intervention}) with an exact norm-preserving orthogonal rotation \(h' = \|h\|_2\,\mathrm{nrm}(\hat h + \eta_l \hat u)\) (where \(u = \hat m_l - (\hat h^\top \hat m_l)\hat h\)) produces nearly indistinguishable results on Qwen3--MuSiQue (\(+6.29\) vs.\ \(+6.66\) pp, with 99.46\% question-level \pass{} agreement), showing that residual-norm inflation is not required for the observed improvement in this setting.
\item \textbf{Model-shared versus dataset-specific windows and window-width sensitivity (Tables~\ref{tab:dataset-window-audit} and~\ref{tab:window-width-sweep}):} In Table~\ref{tab:dataset-window-audit}, dataset-specific dual-high five-layer windows improve the three TriviaQA-RC settings by \(+0.75\), \(+0.95\), and \(+0.30\) pp, respectively, while matching (4/12) or underperforming (5/12) the model-shared window in the remaining nine settings (up to \(-2.60\) pp on Qwen3--HotpotQA). Varying the dual-high window width across \(k \in \{3, 5, 7\}\) layers at fixed \(\eta_{\mathrm{tot}}=0.20\) on MuSiQue (Table~\ref{tab:window-width-sweep}) likewise yields positive \pass{} gains with 95\% CIs above zero across all nine model--width combinations.
\end{itemize}

\subsection{Coverage-Stratified Anatomy, Seed Stability, and Output Diagnostics}
\label{app:behavior}

\begin{table}[tb]
\centering
\footnotesize
\setlength{\tabcolsep}{2pt}
\textit{Panel A: bucket size and mean correct generations.}\par\smallskip
\begin{tabular*}{\columnwidth}{@{\extracolsep{\fill}}lrrrrr@{}}
\toprule
Bucket & \(n\) & Share & \shortstack{BL\\mean} & \shortstack{\mbcc{}\\mean} & Difference \\
\midrule
0 & 9,094 & 36.0 & 0.00 & 0.65 & +0.65 \\
1--2 & 851 & 3.4 & 1.32 & 3.45 & +2.14 \\
3--5 & 712 & 2.8 & 3.41 & 5.14 & +1.74 \\
6--8 & 986 & 3.9 & 7.12 & 6.93 & $-$0.19 \\
9--10 & 13,608 & 53.9 & 9.95 & 9.73 & $-$0.21 \\
\bottomrule
\end{tabular*}
\par\medskip
\textit{Panel B: within-bucket redistribution.}\par\smallskip
\begin{tabular*}{\columnwidth}{@{\extracolsep{\fill}}lrrr@{}}
\toprule
Bucket & Improved & Unchanged & Worsened \\
\midrule
0 & 1160 (12.8) & 7934 (87.2) & 0 (0.0) \\
1--2 & 417 (49.0) & 206 (24.2) & 228 (26.8) \\
3--5 & 362 (50.8) & 146 (20.5) & 204 (28.7) \\
6--8 & 479 (48.6) & 192 (19.5) & 315 (31.9) \\
9--10 & 307 (2.3) & 12491 (91.8) & 810 (6.0) \\
\bottomrule
\end{tabular*}
\caption{Coverage-stratified summary underlying Figure~4 across all 25,251 context-grounded model--question instances. Means denote correct generations out of ten; Panel~B percentages are computed within each baseline-coverage bucket.}
\label{tab:figure4-source}
\end{table}

\begin{table}[tb]
\centering
\footnotesize
\renewcommand{\arraystretch}{0.91}
\setlength{\tabcolsep}{1.8pt}
\begin{tabular*}{\columnwidth}{@{\extracolsep{\fill}}lccr@{}}
\toprule
Dataset & \shortstack{\(k=0\): \(n\)\\rescued (\%)} & \shortstack{Low / High\\mean \(\Delta k\)} & \shortstack{Collapse to 0\\Inc./Same/Dec.} \\
\midrule
\multicolumn{4}{l}{\textit{Qwen3}} \\
\raisebox{0.55ex}{MuSiQue} & \shortstack{1,778\\266/1778 (15.0)} & \shortstack{+2.46\\$-$1.52} & \shortstack{105\\346/1896/175} \\
\addlinespace[1.8pt]
\raisebox{0.55ex}{TriviaQA-RC} & \shortstack{535\\77/535 (14.4)} & \shortstack{+2.78\\$-$0.23} & \shortstack{30\\132/1769/99} \\
\addlinespace[1.8pt]
\raisebox{0.55ex}{SQuAD} & \shortstack{350\\130/350 (37.1)} & \shortstack{+4.35\\$-$0.13} & \shortstack{29\\231/1703/66} \\
\addlinespace[1.8pt]
\raisebox{0.55ex}{HotpotQA} & \shortstack{882\\103/882 (11.7)} & \shortstack{+2.55\\$-$0.51} & \shortstack{58\\171/1696/133} \\
\addlinespace[2pt]
\multicolumn{4}{l}{\textit{Llama}} \\
\raisebox{0.55ex}{MuSiQue} & \shortstack{1,461\\170/1461 (11.6)} & \shortstack{+1.46\\$-$0.95} & \shortstack{82\\400/1705/312} \\
\addlinespace[1.8pt]
\raisebox{0.55ex}{TriviaQA-RC} & \shortstack{376\\57/376 (15.2)} & \shortstack{+1.44\\$-$0.08} & \shortstack{12\\188/1671/141} \\
\addlinespace[1.8pt]
\raisebox{0.55ex}{SQuAD} & \shortstack{229\\64/229 (27.9)} & \shortstack{+2.63\\$-$0.09} & \shortstack{25\\298/1537/165} \\
\addlinespace[1.8pt]
\raisebox{0.55ex}{HotpotQA} & \shortstack{760\\111/760 (14.6)} & \shortstack{+1.90\\$-$0.04} & \shortstack{30\\343/1517/140} \\
\addlinespace[2pt]
\multicolumn{4}{l}{\textit{Gemma}} \\
\raisebox{0.55ex}{MuSiQue} & \shortstack{1,386\\99/1386 (7.1)} & \shortstack{+1.62\\$-$0.11} & \shortstack{28\\253/2057/107} \\
\addlinespace[1.8pt]
\raisebox{0.55ex}{TriviaQA-RC} & \shortstack{364\\21/364 (5.8)} & \shortstack{+0.62\\$-$0.09} & \shortstack{12\\65/1857/78} \\
\addlinespace[1.8pt]
\raisebox{0.55ex}{SQuAD} & \shortstack{220\\26/220 (11.8)} & \shortstack{+1.70\\$-$0.00} & \shortstack{13\\149/1773/78} \\
\addlinespace[1.8pt]
\raisebox{0.55ex}{HotpotQA} & \shortstack{753\\36/753 (4.8)} & \shortstack{+2.20\\$-$0.01} & \shortstack{9\\149/1788/63} \\
\bottomrule
\end{tabular*}
\caption{Per-setting coverage anatomy across the 12 context-grounded evaluations: (col.~2) baseline \(k=0\) count and rescued instances; (col.~3) mean \(\Delta k = k_{\mbcc{}}-k_{\mathrm{BL}}\) in Low (\([1,5]\)) and High (\([6,10]\)) buckets; (col.~4) collapses to \(0\) and increased/unchanged/decreased counts.}
\label{tab:bucket-anatomy-compact}
\end{table}

\begin{table*}[t]
\centering
\footnotesize
\setlength{\tabcolsep}{3pt}
\begin{tabular*}{\textwidth}{@{\extracolsep{\fill}}lrrccc@{}}
\toprule
Grouping bucket (5 seeds) & Fold records & Unique instances & BL \branchacc{} (\%) & \mbcc{} \branchacc{} (\%) & $\Delta$\branchacc{} (pp [95\% CI]) \\
\midrule
$0/5$ correct & 19,000 & 9,906 & 1.15 & 7.79 & $+6.65$ [$+6.19$, $+7.10$] \\
$1/5$ correct & 1,284 & 1,207 & 21.43 & 40.92 & $+19.49$ [$+17.30$, $+21.71$] \\
$2/5$ correct & 985 & 896 & 28.16 & 48.85 & $+20.69$ [$+17.97$, $+23.50$] \\
$3\text{--}4/5$ correct & 2,486 & 1,815 & 77.45 & 72.87 & $-4.58$ [$-6.13$, $-2.97$] \\
$5/5$ correct & 26,747 & 13,865 & 99.03 & 97.41 & $-1.62$ [$-1.82$, $-1.42$] \\
\bottomrule
\end{tabular*}
\caption{Out-of-sample split-seed coverage-stratified evaluation across all 12 context-grounded settings (25,251 model--question instances; 50,502 two-way fold records across 8,417 dataset--question clusters). Five seeds ($A=\{11,22,33,44,55\}$) define baseline coverage buckets while the disjoint five seeds ($B=\{66,77,88,99,110\}$) evaluate $\mbcc{}-\mathrm{BL}$ \branchacc{}, and vice versa. Confidence intervals use 10,000 question-cluster bootstrap replicates within datasets (seed 20261026, unadjusted), resampling all models and both fold directions jointly per question (unique instance counts overlap across the two fold directions and do not sum to 25,251). Reported $\Delta$\branchacc{} values are two-way pooled estimates; low-coverage buckets ($0/5$, $1/5$, $2/5$) are positive in both split directions and $5/5$ is negative in both, whereas the intermediate $3\text{--}4/5$ bucket is direction-sensitive ($+2.41$ [$+0.42$, $+4.46$] pp for $A\to B$ vs.\ $-8.76$ [$-10.47$, $-6.97$] pp for $B\to A$).}
\label{tab:split-seed-anatomy}
\end{table*}

\begin{table*}[t]
\centering
\renewcommand{\arraystretch}{0.91}
\footnotesize
\setlength{\tabcolsep}{3pt}
\begin{tabular*}{\textwidth}{@{\extracolsep{\fill}}p{0.07\textwidth}p{0.12\textwidth}rrrrr@{}}
\toprule
Model & Dataset & Mean \(\Delta\) & SD & Min/Max & Positive & CI \(>0\) \\
\midrule
Qwen3 & MuSiQue & +5.20 & 0.23 & +4.72/+5.50 & 10/10 & 10/10 \\
Qwen3 & TriviaQA-RC & +1.52 & 0.53 & +0.70/+2.05 & 10/10 & 7/10 \\
Qwen3 & SQuAD & +4.98 & 0.14 & +4.75/+5.15 & 10/10 & 10/10 \\
Qwen3 & HotpotQA & +1.65 & 0.24 & +1.35/+2.10 & 10/10 & 9/10 \\
Llama & MuSiQue & +1.17 & 0.88 & +0.04/+2.81 & 10/10 & 5/10 \\
Llama & TriviaQA-RC & +1.04 & 0.52 & +0.40/+1.85 & 10/10 & 4/10 \\
Llama & SQuAD & +2.74 & 0.36 & +2.30/+3.45 & 10/10 & 10/10 \\
Llama & HotpotQA & +4.11 & 0.35 & +3.65/+4.60 & 10/10 & 10/10 \\
Gemma & MuSiQue & +2.19 & 0.25 & +1.90/+2.57 & 10/10 & 10/10 \\
Gemma & TriviaQA-RC & $-$0.20 & 0.19 & $-$0.60/+0.05 & 1/10 & 0/10 \\
Gemma & SQuAD & +1.21 & 0.24 & +0.95/+1.65 & 10/10 & 9/10 \\
Gemma & HotpotQA & +1.90 & 0.21 & +1.70/+2.40 & 10/10 & 10/10 \\
\bottomrule
\end{tabular*}
\caption{Seed-level descriptive stability on context-grounded settings. \(\Delta\) values are paired single-seed accuracy differences in percentage points. Averaging the ten single-seed accuracy differences recovers the corresponding \branchacc{} difference; this table is not a seed-wise decomposition of \pass{}. Positive counts seeds whose paired point estimate is above zero; CI \(>0\) counts seed-level paired question-bootstrap intervals whose lower bound exceeds zero. These seed rows are descriptive related comparisons, not independent tests.}
\label{tab:seed-stability}
\end{table*}

\begin{table*}[t]
\centering
\renewcommand{\arraystretch}{0.91}
\footnotesize
\setlength{\tabcolsep}{2.8pt}
\begin{tabular*}{\textwidth}{@{\extracolsep{\fill}}p{0.07\textwidth}p{0.12\textwidth}rrrrr@{}}
\toprule
Model & Dataset & \(n\) & \(\Delta\) length & Max-token BL/\mbcc{} & Empty BL/\mbcc{} & Changed \\
\midrule
Qwen3 & MuSiQue & 2,417 & +0.39 & 0.25/0.05 & 0.00/0.00 & 65.2 \\
Qwen3 & TriviaQA-RC & 2,000 & +0.20 & 0.01/0.09 & 0.00/0.00 & 38.8 \\
Qwen3 & SQuAD & 2,000 & $-$0.20 & 0.01/0.00 & 0.00/0.00 & 30.9 \\
Qwen3 & HotpotQA & 2,000 & $-$0.07 & 0.03/0.02 & 0.00/0.00 & 36.1 \\
Llama & MuSiQue & 2,417 & +1.12 & 0.00/0.01 & 0.00/0.00 & 80.3 \\
Llama & TriviaQA-RC & 2,000 & $-$0.10 & 0.01/0.02 & 0.00/0.00 & 57.0 \\
Llama & SQuAD & 2,000 & +0.04 & 0.00/0.02 & 0.00/0.00 & 74.6 \\
Llama & HotpotQA & 2,000 & +0.05 & 0.00/0.01 & 0.00/0.00 & 69.8 \\
Gemma & MuSiQue & 2,417 & +0.63 & 0.00/0.03 & 0.17/0.22 & 44.5 \\
Gemma & TriviaQA-RC & 2,000 & +0.13 & 0.00/0.00 & 0.08/0.34 & 31.9 \\
Gemma & SQuAD & 2,000 & +0.42 & 0.00/0.00 & 0.00/0.00 & 36.2 \\
Gemma & HotpotQA & 2,000 & +0.17 & 0.00/0.00 & 0.00/0.01 & 21.9 \\
\bottomrule
\end{tabular*}
\caption{Generation-length, truncation, empty-response, and output-change diagnostics across the 12 context-grounded settings. \(\Delta\) length is the paired question-level mean generated-token difference after averaging each question's ten generations. Max-token and Empty are within-question generation-row rates averaged over questions and reported as percentages. Changed is the percentage of paired questions whose ten cleaned output strings differ as a list between BL and \mbcc{}; the denominator is \(n\) question groups.}
\label{tab:output-drift}
\end{table*}

Tables~\ref{tab:figure4-source} and~\ref{tab:bucket-anatomy-compact} break down how \mbcc{} redistributes correctness across baseline coverage strata (Figure~\ref{fig:figure4}). Across all 25,251 context-grounded instances, gains concentrate in baseline-unsolved (\(k=0\), rescuing 1,160/9,094 instances, or 12.8\%) and low-coverage questions (\(k \in [1,2]\) and \([3,5]\), with mean shifts of \(+2.14\) and \(+1.74\) correct generations out of ten), whereas high-coverage buckets show small mean declines (\(-0.19\) and \(-0.21\); per-setting counts in Table~\ref{tab:bucket-anatomy-compact}). Because Figure~\ref{fig:figure4} and Tables~\ref{tab:figure4-source}--\ref{tab:bucket-anatomy-compact} stratify and evaluate on the same ten baseline samples, Table~\ref{tab:split-seed-anatomy} separates grouping from evaluation by partitioning the ten seeds into disjoint halves \(A=\{11,\ldots,55\}\) and \(B=\{66,\ldots,110\}\), assigning baseline coverage buckets on \(A\) and evaluating \(\mbcc{}-\mathrm{BL}\) \branchacc{} on \(B\) (and swapping \(A\leftrightarrow B\)). Two-way pooled out-of-sample \branchacc{} estimates are \(+6.65\), \(+19.49\), and \(+20.69\) pp in the \(0/5\), \(1/5\), and \(2/5\) buckets and \(-1.62\) pp in \(5/5\); both split directions (\(A\to B\) and \(B\to A\)) are positive in \(0/5\), \(1/5\), and \(2/5\) and negative in \(5/5\) (whereas \(3\text{--}4/5\) is direction-sensitive at \(+2.41\) pp for \(A\to B\) vs.\ \(-8.76\) pp for \(B\to A\)). This check supports gains in low observed-coverage groups when grouping and evaluation use disjoint seeds, alongside a modest high-coverage trade-off from static steering.

Table~\ref{tab:seed-stability} evaluates single-generation stability across each of the ten fixed decoding seeds independently: 111 of 120 model--dataset--seed comparisons are positive, and 94/120 individual seed-level 95\% bootstrap intervals exclude zero, showing that \mbcc{} improves single-seed sampled accuracy in most of the tested model--dataset--seed settings rather than relying solely on multi-sample aggregation. Finally, Table~\ref{tab:output-drift} verifies that generated answer lengths change by less than 1.2 tokens on average across all 12 settings, with negligible maximum-token truncation (\(\le 0.25\%\)) and empty-output rates (\(\le 0.34\%\)), indicating stable output lengths without truncation or empty-response artifacts.

\section{Empirical Scope Boundaries and Scorer Sensitivity}
\label{app:boundary}

\subsection{Question-Only Regime Evaluation}
\label{app:question-only}

\begin{table*}[t]
\centering
\renewcommand{\arraystretch}{0.91}
\footnotesize
\setlength{\tabcolsep}{3pt}
\begin{tabular*}{\textwidth}{@{\extracolsep{\fill}}llrrrrrcrrr@{}}
\toprule
Dataset & Model & \(n\) & BL (\%) & \mbcc{} (\%) & \(\Delta\pass{}\) [95\% CI] & S/D/N & \(\Delta\)\branchacc{} & \(\Delta\)MV & \(\Delta\)Fixed \\
\midrule
TriviaQA-QOnly & Qwen3 & 2,000 & 46.2 & 46.8 & +0.5 [$-$0.8,+1.8] & 89/79/+10 & $-$1.1 & $-$1.3 & $-$1.1 \\
TriviaQA-QOnly & Llama & 2,000 & 63.7 & 63.9 & +0.3 [$-$0.5,+1.1] & 38/33/+5 & $-$1.7 & $-$0.2 & $-$0.6 \\
TriviaQA-QOnly & Gemma & 2,000 & 63.1 & 65.0 & +1.9 [+1.1,+2.6] & 51/14/+37 & $-$0.4 & +0.5 & +0.3 \\
NQ-Open & Qwen3 & 2,000 & 22.2 & 24.1 & +1.8 [+0.8,+2.9] & 79/43/+36 & +1.0 & +1.4 & +1.3 \\
NQ-Open & Llama & 2,000 & 35.6 & 37.0 & +1.3 [+0.2,+2.4] & 73/47/+26 & +1.1 & +1.5 & +1.6 \\
NQ-Open & Gemma & 2,000 & 33.0 & 33.3 & +0.4 [$-$0.3,+1.0] & 26/19/+7 & +0.1 & +0.0 & $-$0.2 \\
FreebaseQA & Qwen3 & 2,000 & 57.5 & 56.1 & $-$1.4 [$-$2.6,$-$0.1] & 70/97/$-$27 & $-$1.3 & $-$0.9 & $-$0.9 \\
FreebaseQA & Llama & 2,000 & 74.7 & 77.2 & +2.6 [+1.7,+3.5] & 76/24/+52 & +17.6 & +13.3 & +15.2 \\
FreebaseQA & Gemma & 2,000 & 77.4 & 77.0 & $-$0.5 [$-$1.2,+0.3] & 25/34/$-$9 & $-$1.4 & $-$0.9 & $-$1.1 \\
\bottomrule
\end{tabular*}
\caption{Per-setting results across the nine question-only evaluations (no supporting context). BL and \mbcc{} report \pass{} (\%); all \(\Delta\) columns are in percentage points. The large apparent gain on FreebaseQA--Llama under official exact matching reflects trailing-period suppression rather than new semantic knowledge (see Table~\ref{tab:freebase-punctuation}).}
\label{tab:question-only-full}
\end{table*}

\begin{table*}[t]
\centering
\renewcommand{\arraystretch}{0.91}
\footnotesize
\setlength{\tabcolsep}{1.5pt}
\begin{tabular*}{\textwidth}{@{\extracolsep{\fill}}L{0.160\textwidth}rrC{0.126\textwidth}C{0.126\textwidth}C{0.122\textwidth}C{0.122\textwidth}c@{}}
\toprule
Variant & Cells & Model-q rows & \(\Delta\) \pass{} [95\% CI] & \(\Delta\) \branchacc{} [95\% CI] & \(\Delta\) MV [95\% CI] & \(\Delta\) Fixed [95\% CI] & S/D/N \\
\midrule
Official exact aggregate & 9 & 18,000 & +0.8 [+0.4,+1.1] & +1.5 [+1.3,+1.8] & +1.5 [+1.1,+1.8] & +1.6 [+1.2,+2.0] & 527/390/+137 \\
Punctuation-robust FreebaseQA & 9 & 18,000 & +0.5 [+0.1,+0.8] & $-$0.5 [$-$0.7,$-$0.2] & +0.0 [$-$0.3,+0.3] & $-$0.1 [$-$0.4,+0.2] & 481/397/+84 \\
Eight-cell (excl.\ FBQA--Llama) & 8 & 16,000 & +0.5 [+0.2,+0.9] & $-$0.5 [$-$0.7,$-$0.2] & +0.0 [$-$0.4,+0.3] & $-$0.1 [$-$0.5,+0.2] & 451/366/+85 \\
\bottomrule
\end{tabular*}
\caption{Question-only aggregates. Scorer-sensitivity and cell-exclusion rows are reported as separate estimands; the eight-cell aggregate excludes the punctuation-sensitive Llama--FreebaseQA exact-scorer cell and reports the corresponding eight-cell S/D/N counts. Intervals are pointwise paired question-cluster bootstrap intervals.}
\label{tab:question-only-aggregate}
\end{table*}

To test whether pre-generation contrast steering transfers when answers must be retrieved purely from parametric memory without supporting context, Tables~\ref{tab:question-only-full} and~\ref{tab:question-only-aggregate} report full evaluations across TriviaQA-QOnly, NQ-Open, and FreebaseQA (each using directions estimated from its own question-only training pool under the same frozen model windows and \(\eta_{\mathrm{tot}}=0.20\) dose). Whereas \pass{} improves in all 12 context-grounded settings (with 11/12 CIs above zero, and \branchacc{}, MV, and Fixed each improving in 11/12 settings), question-only effects are small and inconsistent across metrics: on TriviaQA-QOnly, slight \pass{} increases (\(+0.3\) to \(+1.9\) pp) coincide with negative \branchacc{} shifts on Qwen3 and Llama (\(-1.1\) and \(-1.7\) pp), while FreebaseQA is negative on both Qwen3 (\(-1.4\) pp) and Gemma (\(-0.5\) pp). Excluding the punctuation-confounded FreebaseQA--Llama cell analyzed below, the eight-cell aggregate yields \(+0.53\) pp in \pass{} (\([+0.2, +0.9]\)) alongside \(-0.46\) pp in \branchacc{}, \(+0.01\) pp in MV, and \(-0.09\) pp in Fixed (\(S/D/N = 451/366/{+}85\); Table~\ref{tab:question-only-aggregate}).

\subsection{Matched TriviaQA Context-vs.-No-Context Comparison}
\label{app:matched-triviaqa}

\begin{table*}[t]
\centering
\renewcommand{\arraystretch}{0.91}
\footnotesize
\setlength{\tabcolsep}{2.2pt}
\begin{tabular}{p{0.08\textwidth}p{0.17\textwidth}p{0.17\textwidth}p{0.17\textwidth}p{0.17\textwidth}p{0.17\textwidth}}
\toprule
Model & Pass@10 & BranchAcc & MV & Fixed & BestF1 \\
\midrule
Qwen3 & +1.62 [$-$2.06,+5.46] & +3.57 [+0.63,+6.53] & +3.83 [+0.29,+7.37] & +3.54 [+0.00,+7.08] & +0.61 [$-$2.55,+3.91] \\
Llama & +2.51 [+0.15,+5.01] & +2.94 [+1.15,+4.72] & +1.92 [$-$1.62,+5.16] & +1.33 [$-$1.92,+4.72] & +1.27 [$-$0.60,+3.12] \\
Gemma & $-$0.44 [$-$2.80,+1.92] & +0.97 [+0.03,+2.01] & +0.88 [$-$0.88,+2.65] & +0.29 [$-$1.47,+2.06] & +0.33 [$-$1.42,+2.13] \\
\bottomrule
\end{tabular}
\caption{Matched TriviaQA difference-in-differences on the 339-question exact intersection. Every cell reports \((\mbcc{}-\mathrm{BL})_{\mathrm{RC}}-(\mbcc{}-\mathrm{BL})_{\mathrm{QOnly}}\) in percentage points with a paired confidence interval. RC and QOnly represent matched observational regimes rather than randomized context assignments.}
\label{tab:matched-triviaqa-functional}
\end{table*}

\begin{table*}[t]
\centering
\renewcommand{\arraystretch}{0.91}
\footnotesize
\setlength{\tabcolsep}{2pt}
\begin{tabular*}{\textwidth}{@{\extracolsep{\fill}}p{0.08\textwidth}p{0.13\textwidth}rrrr@{}}
\toprule
Model & Representation & Crossfit RC & Crossfit QOnly & Crossfit diff [CI] & Local diff [CI] \\
\midrule
Qwen3 & $\Delta h$ & +0.44 & +0.14 & +0.30 [$-$0.08,+0.66] & +0.21 [$-$0.28,+0.70] \\
Qwen3 & $r_{\mathrm{end}}$ & +1.11 & +0.59 & +0.52 [+0.07,+0.99] & +0.13 [$-$0.32,+0.57] \\
Llama & $\Delta h$ & +0.31 & +0.11 & +0.20 [$-$0.09,+0.47] & +0.08 [$-$0.27,+0.45] \\
Llama & $r_{\mathrm{end}}$ & +0.71 & +0.05 & +0.66 [+0.42,+0.89] & +0.26 [$-$0.02,+0.53] \\
Gemma & $\Delta h$ & +1.25 & +0.39 & +0.86 [+0.10,+1.66] & +0.62 [$-$0.56,+1.77] \\
Gemma & $r_{\mathrm{end}}$ & +2.35 & +1.32 & +1.03 [+0.40,+1.70] & +0.40 [$-$0.36,+1.19] \\
\bottomrule
\end{tabular*}
\caption{Matched TriviaQA geometry summaries. Cosine-alignment values are multiplied by 100. Cross-fitted alignment is positive but small across models; these quantities are descriptive boundary diagnostics and do not identify a distinct causal regime.}
\label{tab:matched-triviaqa-geometry}
\end{table*}

Because TriviaQA appears in both reading-comprehension (RC) and question-only (QOnly) forms, we further compare \mbcc{} on the exact 339 evaluation questions shared by both splits (Tables~\ref{tab:matched-triviaqa-functional} and~\ref{tab:matched-triviaqa-geometry}). On this identical question set, the paired difference-in-differences \((\mbcc{}-\mathrm{BL})_{\mathrm{RC}} - (\mbcc{}-\mathrm{BL})_{\mathrm{QOnly}}\) in \branchacc{} is significantly positive across all three models (\(+3.57\), \(+2.94\), and \(+0.97\) pp for Qwen3, Llama, and Gemma; Table~\ref{tab:matched-triviaqa-functional}), accompanied by consistently stronger cross-fitted gradient--geometry alignment in the RC regime (Table~\ref{tab:matched-triviaqa-geometry}). While observational rather than a randomized intervention on context, this matched comparison suggests that when supporting evidence is present in the prompt, answer competition reflects a more coherent evidence-selection bottleneck amenable to a shared prefill correction vector.

\subsection{FreebaseQA Trailing-Punctuation Sensitivity}
\label{app:freebase-punctuation}

\begin{table*}[t]
\centering
\renewcommand{\arraystretch}{0.91}
\footnotesize
\begin{minipage}[t]{0.52\textwidth}
\vspace{0pt}
\setlength{\tabcolsep}{3pt}
\textit{Panel A: official and punctuation-robust outcome deltas.}\par\smallskip
\begin{tabular*}{\linewidth}{@{\extracolsep{\fill}}lC{0.24\linewidth}C{0.24\linewidth}C{0.23\linewidth}@{}}
\toprule
Model & Official P/B & Robust P/B & Robust S/D/N \\
\midrule
Qwen3 & $-$1.4 / $-$1.3 & $-$1.4 / $-$1.3 & 70/98/$-$28 \\
Llama & +2.6 / +17.6 & +0.0 / $-$0.5 & 30/30/+0 \\
Gemma & $-$0.5 / $-$1.4 & $-$0.5 / $-$1.3 & 25/34/$-$9 \\
\bottomrule
\end{tabular*}
\end{minipage}\hfill
\begin{minipage}[t]{0.44\textwidth}
\vspace{0pt}
\setlength{\tabcolsep}{3pt}
\textit{Panel B: branch-row punctuation counts.}\par\smallskip
\begin{tabular*}{\linewidth}{@{\extracolsep{\fill}}lcc@{}}
\toprule
Model & \shortstack{Miss $\to$ hit\\BL/MBCC} & \shortstack{Ending period (\%)\\BL/MBCC} \\
\midrule
Qwen3 & 2/0 & 1.52/1.17 \\
Llama & 3,679/68 & 27.82/0.84 \\
Gemma & 13/21 & 0.35/0.34 \\
\bottomrule
\end{tabular*}
\end{minipage}
\caption{FreebaseQA trailing-punctuation sensitivity analysis. Panel~A compares \(\Delta\pass{} / \Delta\branchacc{}\) (pp) under the official exact-match scorer versus a punctuation-insensitive scorer. Panel~B reports dev-set generation rows (out of 20,000 per arm) converting from exact-match miss to hit after stripping trailing punctuation, alongside the rate of outputs ending with a period.}
\label{tab:freebase-punctuation}
\end{table*}

In Table~\ref{tab:question-only-full}, Llama on FreebaseQA exhibits an unusually large jump of \(+17.6\) pp in \branchacc{} (\(+2.6\) pp in \pass{}) under FreebaseQA's official exact-match scorer, which does not strip terminal punctuation. Table~\ref{tab:freebase-punctuation} reveals the mechanism behind this outlier: in the Llama--FreebaseQA training pool, 2,675 of 5,793 target--competitor pairs (46.18\%) consist of the exact same entity string differing only by a trailing period (e.g., \texttt{Paris.} penalized as wrong vs.\ \texttt{Paris} scored as right). Consequently, \mbcc{} learns a formatting direction that suppresses trailing periods on held-out generations from 27.82\% down to 0.84\% (stripping trailing punctuation converts 3,679 baseline dev outputs and 68 \mbcc{} outputs from exact-match misses to hits; Panel~B). Under a punctuation-insensitive scorer (Panel~A), the Llama--FreebaseQA \pass{} gain disappears (\(+0.0\) pp \pass{}, \(-0.5\) pp \branchacc{}, \(S/D/N = 30/30/0\)), whereas Qwen3 and Gemma are virtually unaffected (\(\le 1.52\%\) period rate). We therefore exclude this formatting-confounded cell from the eight-cell question-only aggregate in Table~\ref{tab:decomposition_scope} while reporting both exact and punctuation-robust aggregates in Table~\ref{tab:question-only-aggregate}.

\subsection{Cross-Dataset Direction Transfer and Question-Type Heterogeneity}
\label{app:transfer}

\begin{table*}[t]
\centering
\renewcommand{\arraystretch}{0.91}
\footnotesize
\setlength{\tabcolsep}{2.0pt}
\begin{tabular*}{\textwidth}{@{\extracolsep{\fill}}l>{\raggedright\arraybackslash}p{0.188\textwidth}rrrcc@{}}
\toprule
Transfer / subset & Eval split / type & $n$ & BL (\%) & Xfer (\%) & $\Delta$\pass{} [95\% CI] & $\Delta$\branchacc{} [95\% CI] \\
\midrule
MuSiQue$\to$HotpotQA & Frozen 2,000-question eval subset & 2,000 & 55.90 & 57.65 & $+1.75$ [$+0.50$,$+3.05$] & $+1.43$ [$+0.26$,$+2.66$] \\
HotpotQA$\to$MuSiQue & Full official dev & 2,417 & 26.44 & 31.94 & $+5.50$ [$+4.14$,$+6.87$] & $+4.41$ [$+3.28$,$+5.51$] \\
MuSiQue$\to$2WikiMultiHopQA & Frozen 2,000-question eval subset & 2,000 & 46.65 & 44.55 & $-2.10$ [$-4.00$,$-0.25$] & $-1.45$ [$-3.07$,$+0.22$] \\
\midrule
\quad 2Wiki type & \texttt{compositional} & 860 & -- & -- & $+7.56$ [$+5.12$,$+10.12$] & -- \\
\quad 2Wiki type & \texttt{inference} & 265 & -- & -- & $+6.04$ [$+2.64$,$+9.81$] & -- \\
\quad 2Wiki type & \texttt{comparison} & 485 & -- & -- & $-6.39$ [$-9.90$,$-2.89$] & -- \\
\quad 2Wiki type & \texttt{bridge\_comparison} & 390 & -- & -- & $-23.59$ [$-28.72$,$-18.21$] & -- \\
\bottomrule
\end{tabular*}
\caption{Cross-dataset direction transfer on Qwen3-8B under the frozen deployment interface (0-based layers 17--21, $\eta_l=0.04$, prefill-only, ten seeds; 5,000-replicate paired question-bootstrap 95\% CIs, seed 20260714, unadjusted). Source directions come from the frozen MuSiQue (1,219 pairs) or HotpotQA (939 pairs) training pools; for HotpotQA$\to$MuSiQue and MuSiQue$\to$2WikiMultiHopQA, underlying BL$\to$Xfer \branchacc{} values are $22.52\%\to 26.93\%$ ($+4.41$ pp) and $40.39\%\to 38.94\%$ ($-1.45$ pp; $52.89\%\to 54.32\%$ on MuSiQue$\to$HotpotQA). The four 2WikiMultiHopQA rows stratify the 2,000 evaluation questions by official dataset \texttt{type} (sample-weighted subgroup $\Delta$\pass{} recovers $-2.10$ pp).}
\label{tab:cross-dataset-transfer}
\end{table*}

Table~\ref{tab:cross-dataset-transfer} evaluates cross-dataset direction transfer on Qwen3-8B under the frozen deployment protocol (layers 17--21, $\eta_l=0.04$, ten seeds, with no target-dataset re-estimation; 2WikiMultiHopQA~\cite{ho2020constructing} is also unseen during shared window selection in Eq.~\eqref{eq:window_selection}). Cross-dataset reuse is selective: bidirectional transfer between MuSiQue and HotpotQA improves both \pass{} ($+1.75$ and $+5.50$ pp) and \branchacc{} ($+1.43$ and $+4.41$ pp), whereas applying the MuSiQue direction to 2WikiMultiHopQA changes overall \pass{} by $-2.10$ pp ([$-4.00$, $-0.25$]) and \branchacc{} by $-1.45$ pp ([$-3.07$, $+0.22$]). Stratified by 2WikiMultiHopQA's official question types, the MuSiQue direction improves \texttt{compositional} ($+7.56$ pp) and \texttt{inference} ($+6.04$ pp) questions, while reducing two-entity \texttt{comparison} ($-6.39$ pp) and \texttt{bridge\_comparison} ($-23.59$ pp) items. These results show dataset- and question-type-dependent transfer, without identifying the mechanism responsible for the heterogeneity.

\section{Computational Cost and Runtime Profiling}
\label{app:cost}

\begin{table*}[t]
\centering
\renewcommand{\arraystretch}{0.91}
\footnotesize
\setlength{\tabcolsep}{2pt}
\begin{tabular*}{\textwidth}{@{\extracolsep{\fill}}>{\raggedright\arraybackslash}p{0.14\textwidth}>{\raggedright\arraybackslash}p{0.26\textwidth}C{0.06\textwidth}C{0.09\textwidth}C{0.11\textwidth}C{0.09\textwidth}>{\raggedright\arraybackslash}p{0.17\textwidth}@{}}
\toprule
Stage & Measured items & Repeats & End-to-end sec & Primary throughput & Peak GPU (GB) & Note \\
\midrule
Sampled answer pool & 500 questions; 5,000 branches (10 seeds/question); 25,847--25,850 tokens; retained pairs: n/a; denominator: branches & 2 & 188.12 & 27.32 gen/s & 68.70 & 42.38 engine gen/s in steady state. \\
Direction extraction (EAD) & 500 pairs; 500 retained pairs; generated tokens: n/a; denominator: pairs & 3 & 297.01 & 1.84 pairs/s & 20.02 & 271.90 sec compute; 543.79 ms/pair. \\
Direction extraction (MBCC) & 500 pairs; 500 retained pairs; generated tokens: n/a; denominator: pairs & 3 & 479.84 & 1.11 pairs/s & 36.03 & \(1.62\times\) EAD end-to-end wall time. \\
Held-out deployment (baseline) & 500 questions; 500 branches (1 seed/question, seed 11); retained pairs: n/a; 2,756 tokens; throughput denominator: generated tokens; latency denominator: branches & 3 & 211.29 & 14.07 tok/s & 19.77 & 391.86 ms/steady-state branch. \\
Held-out deployment (fixed direction) & 500 questions; 500 branches (1 seed/question, seed 11); retained pairs: n/a; 2,972 tokens; throughput denominator: generated tokens; latency denominator: branches & 3 & 220.54 & 14.51 tok/s & 19.79 & 409.80 ms/steady-state branch. \\
\bottomrule
\end{tabular*}
\caption{End-to-end wall-time, throughput, and peak single-GPU memory across pipeline stages (profiled on Qwen3-8B with one NVIDIA A800 80GB GPU). Measured items state the row-specific cohort size and throughput denominator. The deployment rows are single-seed (seed 11), so they report 500 branches per repeat rather than 5,000 \pass{} branches. Primary throughput uses the stage-specific profiled compute interval, whereas End-to-end sec uses the outer process interval. For deployment, tok/s is normalized by generated tokens and ms/branch by branches. Peak GPU is the single-card NVML-observed peak described in the text. Token-normalized generation throughput is the main comparable deployment metric because natural output lengths differ by mode.}
\label{tab:cost}
\end{table*}

\begin{table*}[t]
\centering
\renewcommand{\arraystretch}{0.91}
\footnotesize
\setlength{\tabcolsep}{2.5pt}
\begin{tabular*}{\textwidth}{@{\extracolsep{\fill}}lrrrr@{}}
\toprule
Model (MuSiQue source pool) & Retained pairs (90/10 split) & Optimizer steps (5 ep.) & BiPO selected LR (GPU h) & BiPO 2-LR grid (GPU h) \\
\midrule
Qwen3-8B & 1,219 (1,097 / 122) & 1,375 & 2.687 & 5.214 \\
Llama-3.1-8B-Instruct & 4,414 (3,973 / 441) & 4,970 & 9.627 & 18.679 \\
Gemma-2-9B-it & 2,646 (2,381 / 265) & 2,980 & 6.735 & 13.019 \\
\bottomrule
\end{tabular*}
\caption{Measured cumulative single-GPU wall-clock hours (one NVIDIA A800 80GB PCIe GPU) for offline BiPO direction optimization on MuSiQue, reporting both the selected learning-rate run ($5\times 10^{-4}$, including 5 training epochs, per-epoch internal validation, and reference scoring) and the full two-candidate grid ($\{10^{-4}, 5\times 10^{-4}\}$ plus reference scoring). Timings include outer model loading and exclude shared answer-pool sampling, layer-window selection, final checkpoint export, held-out generation, and CPU scoring.}
\label{tab:bipo-cost}
\end{table*}

Table~\ref{tab:cost} profiles end-to-end wall-clock latency, compute throughput, and single-card NVML peak GPU memory across all stages of the pipeline on Qwen3-8B using a single NVIDIA A800 80GB PCIe GPU (bfloat16 weights, SDPA attention, CUDA~12.8, PyTorch~2.8.0, Transformers~4.55.2, and vLLM~0.10.2; CPU-side scoring and bootstrap analyses ran on an Intel Core i7-13700KF workstation with 125~GiB RAM). Offline training-pool generation uses batched vLLM decoding (batch size 32 in full pool runs; profiled at batch size 128 in Table~\ref{tab:cost}, reaching 27.32~generations/s over the profiled compute interval and 42.38~generations/s in steady state). On 500 retained Qwen3-8B training pairs, one-time offline \mbcc{} gradient extraction averages 479.842~s end-to-end (450.482~s in the gradient loop; \(1.62\times\) EAD's forward-only 297.01~s) and peaks at 36.03~GB VRAM without parameter gradients. Comparing offline direction-construction costs on MuSiQue (including model loading while excluding shared answer-pool sampling, window selection, vector export, and dev evaluation), linearly extrapolating Qwen3-8B's 500-pair timing to all 1,219 MuSiQue pairs yields 1,127.6--1,169.9~s (18.79--19.50~min), compared with 2.687~GPU hours for a single 5-epoch BiPO candidate (\(8.27\text{--}8.58\times\) longer) or 5.214~GPU hours with two-LR selection (\(16.04\text{--}16.65\times\) longer; 9.627--18.679~h on Llama and 6.735--13.019~h on Gemma in Table~\ref{tab:bipo-cost}). The lower estimate keeps non-gradient overhead fixed while scaling gradient time; the upper estimate scales the entire measured process time with the number of pairs.

At held-out inference (profiled over 500 questions at batch size~1), prefill-only \mbcc{} adds virtually zero memory overhead relative to unmodified Hugging Face generation (19.79 vs.\ 19.77~GB peak VRAM): \mbcc{} generates 7.8\% more output tokens on average (2,972 vs.\ 2,756 tokens) with 4.4\% higher end-to-end wall time (220.54 vs.\ 211.29~s) and comparable token-normalized throughput (14.51 vs.\ 14.07~tokens/s). Once extracted offline, \mbcc{} directions can thus be deployed in standard KV-cached multi-sample inference with no decoding-step intervention.

\end{document}